\documentclass[11pt,letterpaper]{article}

\usepackage[margin=1.0in]{geometry}
\usepackage[T1]{fontenc}
\usepackage[utf8]{inputenc}
\usepackage{lmodern}
\usepackage{microtype}
\usepackage{amsmath,amssymb,amsfonts}
\usepackage{graphicx}
\usepackage{booktabs}
\usepackage{array}
\usepackage{multirow}
\usepackage{tabularx}
\usepackage[table]{xcolor}
\usepackage{caption}
\usepackage{subcaption}
\usepackage{float}
\usepackage{placeins}
\usepackage{enumitem}
\usepackage{fancyhdr}
\usepackage{titlesec}
\usepackage[numbers,sort&compress]{natbib}
\usepackage[colorlinks=true,linkcolor=blue!60!black,citecolor=blue!60!black,urlcolor=blue!60!black]{hyperref}

\setlist[itemize]{leftmargin=1.4em,itemsep=2pt,topsep=3pt}

\titleformat{\section}{\large\bfseries\sffamily}{\thesection}{0.65em}{}
\titleformat{\subsection}{\normalsize\bfseries\sffamily}{\thesubsection}{0.55em}{}
\titlespacing*{\section}{0pt}{1.3em}{0.45em}
\titlespacing*{\subsection}{0pt}{0.95em}{0.3em}

\fancypagestyle{plain}{\fancyhf{}\fancyfoot[C]{\small\thepage}}

\newcommand{\erank}{\operatorname{erank}}
\newcommand{\rspec}{r_{\mathrm{spec}}}
\newcommand{\dx}{\Delta x}
\newcommand{\dhat}{\hat{\Delta x}}
\newcommand{\R}{\mathbb{R}}

\begin{document}

\thispagestyle{plain}

\begin{center}
  {\LARGE\bfseries\sffamily Operon-aware graph models for bacterial stress dynamics, epistasis, and cross-species benchmarking\par}
  \vspace{0.8em}
  {\large Asmidisha Ghosh$^{1,*}$ \quad and \quad Aditya Sharma$^{1,*}$\par}
  \vspace{0.4em}
  {\small $^{1}$Indian Institute of Technology Jodhpur, Jodhpur, Rajasthan, India$^{\dagger}$\par}
  \vspace{0.25em}
  {\small $^{*}$Correspondence: \href{mailto:p25bb0202@iitj.ac.in}{p25bb0202@iitj.ac.in}, \href{mailto:p25ai0201@iitj.ac.in}{p25ai0201@iitj.ac.in}\par}
  \vspace{0.2em}
  {\footnotesize $^{\dagger}$Conducted independently outside the authors' doctoral programmes without institutional funding or resources.\par}
\end{center}

\vspace{0.2em}
\noindent\rule{\textwidth}{0.6pt}

\begin{abstract}
\noindent Forecasting how bacteria remodel gene expression across unseen environments and newly sequenced genomes remains difficult because prokaryotic regulation couples local promoter sequence with polycistronic operon organization. Existing perturbation benchmarks often overstate progress by rewarding models that memorize species-invariant basal shifts or exploit transcription-factor names hidden inside condition prompts. Here we introduce a zero-leakage multi-species benchmark spanning 29 bacterial strains and four harmonized external species, and compare parameter-matched supervised operon graph attention networks (OperonGAT) against self-supervised joint-embedding predictive world models (Op-JEPA). Under strict phylogenetic, project, and stress holdouts, supervised OperonGAT eliminates pervasive basal-expression shortcuts, leads direct gene-level forecasting, retains nearly three-quarters of its predictive correlation when unstressed baseline RNA-seq is withheld, and yields consistent cross-species gains when stacked on top of a frozen bacterial promoter language model. Conversely, self-supervised Op-JEPA excels wherever structured latent geometry is required: it prevents silent representation collapse, separates epistatic genetic-by-environment interactions from additive shifts, localizes disrupted transcription-factor regulons across Gram-negative and Gram-positive clades without knockout training data, and improves cross-species adaptation under severe data scarcity. Finally, controlled transfer audits reveal three persistent boundaries: cross-compendium negative transfer, additive dominance on unseen media-treatment combinations, and failure to transfer across RNA-seq and microarray platforms.
\end{abstract}

\vspace{0.15em}
\noindent\colorbox{gray!7}{\parbox{\dimexpr\textwidth-2\fboxsep\relax}{%
  \small
  \textbf{Author Summary.}
  Bacteria adapt to sudden shifts in nutrients, temperature, acidity, or chemical stress by switching entire neighborhoods of adjacent genes—called operons—on or off together. Most biological foundation models score one gene or promoter at a time, missing this physical operon wiring, and many perturbation benchmarks inadvertently let algorithms guess responses from resting expression alone. We built a zero-leakage multi-species benchmark comparing two parameter-matched operon graph models: a supervised predictor and a self-supervised world model. Coupling bacterial promoter models with operon graphs improves cross-species forecasting even without baseline RNA-seq, while the self-supervised world model pinpoints hidden gene-by-environment interactions across distantly related bacteria and adapts best when data are scarce—while exposing clear transfer ceilings for future models.
}}
\vspace{0.25em}


\vspace{0.15em}
\noindent\rule{\textwidth}{0.6pt}
\vspace{0.3em}

\section{Introduction}

Bacteria survive fluctuating nutrient, oxidative, osmotic, thermal, and chemical environments by rapidly reconfiguring genome-wide transcription \citep{avican2021,lamoureux2023}. Unlike eukaryotic genomes, bacterial genes are physically grouped into polycistronic operons that share upstream promoters, transcriptional terminators, and local supercoiling dynamics \citep{fang2017,elfmann2024}. When a gene changes chromosomal neighborhood across lineages, its environmental response can invert even while its coding sequence remains highly conserved. A computational model that forecasts bacterial stress responses across unseen conditions or newly sequenced species must therefore integrate three sources of information: protein and proximal promoter sequence, polycistronic operon topology, and a structured representation of the environmental shift.

Recent progress in biological foundation models has followed two largely separate tracks. Bacterial DNA and promoter language models learn rich cis-regulatory sequence features from millions of prokaryotic genomes \citep{dufault2026}, while protein language models capture biochemical function across deep evolutionary distances \citep{lin2023}. Yet single-gene sequence encoders treat each locus as an isolated token, ignoring the polycistronic context that couples co-transcribed genes. In parallel, perturbation-response benchmarks in both mammalian and microbial systems have shown that deep neural models frequently fail to beat simple linear or mean-shift baselines once data leakage and shared basal baselines are removed \citep{ahlmanneltze2025,luecken2025,litman2025}. In bacterial compendia, two subtler pitfalls compound this problem: condition-blind models can achieve deceptively high genome-wide correlation merely by predicting each gene's average stress propensity from its unstressed baseline level $x_0$, and text-conditioned models can cheat if stress prompts mention regulon or transcription-factor names.

Self-supervised joint-embedding predictive architectures (JEPAs) offer an appealing alternative to purely supervised regression \citep{assran2023,balestriero2026}. By learning to predict latent state transitions conditioned on an environmental action vector rather than regressing noisy read counts directly, a JEPA world model can in principle isolate regulatory geometry, detect non-additive interactions (epistasis), and adapt to data-scarce species. Whether those theoretical advantages translate into real gains over a parameter-matched supervised graph network on bacterial RNA-seq—and how to guard against silent representation collapse in compact perturbation regimes \citep{bardes2021,sun2026,xu2026}—has remained an open empirical question.

Here we answer that question through a unified, zero-leakage evaluation spanning the 29-strain PGX bacterial stress transcriptomics atlas (GSE152295) \citep{avican2021} and four harmonized external compendia covering \textit{Escherichia coli} K-12 MG1655, \textit{Pseudomonas aeruginosa} PAO1, \textit{Bacillus subtilis} 168, and \textit{Salmonella enterica} LT2 \citep{lamoureux2023,catoiu2024,rajput2022_paeru,moretto2015}. By enforcing exact inference parameter parity between a supervised operon graph attention network (OperonGAT) and a self-supervised operon world model (Op-JEPA), we establish a clear division of labor. Supervised OperonGAT leads direct gene-level forecasting, augments frozen bacterial promoter language models across unseen species, and retains nearly three-quarters of its predictive correlation when baseline RNA-seq is withheld entirely. Self-supervised Op-JEPA leads representation-driven tasks: it detects contrast-level transcriptional epistasis, matches supervised latent localization of disrupted transcription-factor regulons across Gram-positive and Gram-negative clades, and accelerates target adaptation when only ten training profiles are available. At the same time, controlled transfer audits map three sharp boundaries where current bacterial perturbation models still fail: pooling heterogeneous compendia triggers negative transfer, an additive media-plus-treatment baseline outperforms neural networks on unseen condition combinations, and RNA-seq models fail to transfer across platforms to microarrays.

\section{Results}

\subsection{Problem setup and operon-aware modeling framework}

\begin{figure}[!tbp]
  \centering
  \includegraphics[width=\textwidth]{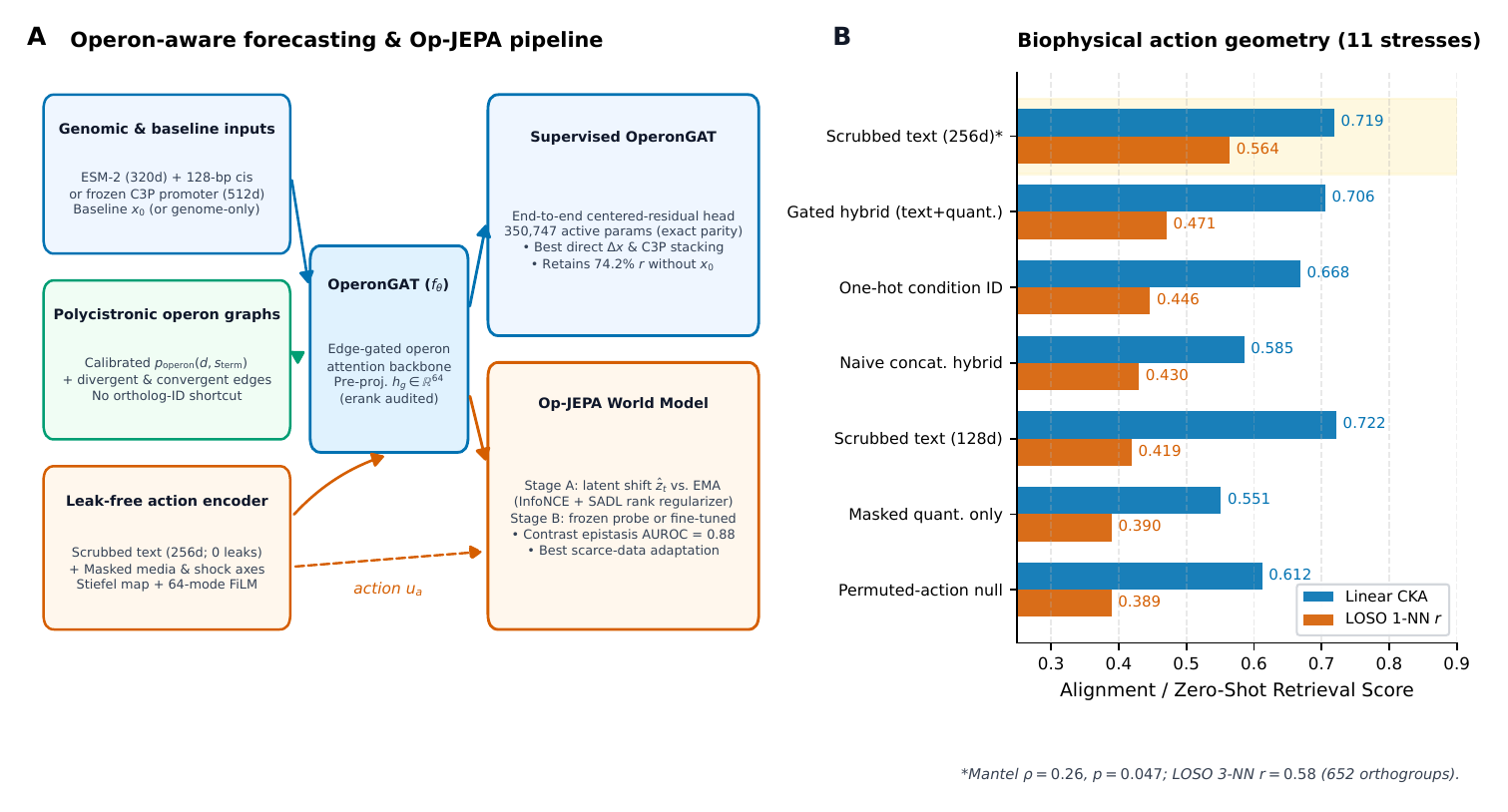}
  \caption{\textbf{Operon-aware modeling architecture and leak-free biophysical action geometry.}
  \textbf{A}, Parameter-matched pipelines for supervised OperonGAT and two-stage Op-JEPA (350,747 active inference parameters each), coupling protein and promoter representations with calibrated polycistronic operon graphs under FiLM action conditioning.
  \textbf{B}, Alignment between seven action encodings and empirical stress similarity across 652 conserved PGX orthogroups, comparing linear CKA (blue) and leave-one-stress-out 1-nearest-neighbor retrieval (orange). The highlighted top row marks the strongest zero-shot encoding.}
  \label{fig:fig1}
\end{figure}

Forecasting how an unmeasured bacterial genome responds to an environmental shift requires coupling per-gene sequence cues with local chromosomal neighborhoods. Our framework combines three standardized inputs for each genome and condition (Fig.~\ref{fig:fig1}A). First, each coding sequence carries frozen protein embeddings \citep{lin2023} paired with proximal promoter and genomic-architecture descriptors—or frozen embeddings from a bacterial promoter language model \citep{dufault2026}. These sequence features are optionally paired with the gene's unstressed baseline expression $x_0$, which is withheld completely in genome-only mode. Second, adjacent coding sequences along each replicon form a sequence-calibrated polycistronic operon graph. This graph captures co-directional co-transcription alongside divergent promoters and convergent terminators, enabling local message passing without exposing orthogroup identities. Third, a leak-free action encoder combines frozen text embeddings of scrubbed biophysical descriptions \citep{vera2026} with explicitly masked media and shock descriptors. An orthogonality-preserving linear map (Stiefel projection) anchors each action vector to the unstressed control and drives condition-specific feature scaling and shifting through feature-wise linear modulation (FiLM) \citep{perez2018}.

Given these inputs, each model predicts the genome-wide $\log_2$ fold-change vector $\dx$ relative to an unstressed control. Evaluating models solely by raw genome-wide Pearson correlation $r$ can conceal severe shortcuts, because many bacterial genes move consistently up or down across almost any stress. A model that ignores the environmental prompt can therefore still score deceptive raw correlation. We pair raw $r$ with condition-specific correlation ($\rspec$), computed after subtracting each gene's cross-condition mean response so that any condition-blind model scores exactly zero. To separate the training objective from network capacity, supervised OperonGAT and self-supervised Op-JEPA share the identical operon-graph backbone and active inference parameter budget (Supplementary Table~S3). Model development uses the 29-strain PGX stress atlas under strict phylogenetic and stress holdouts. External generalization, epistasis localization, and platform transfer are tested on a harmonized four-species RNA-seq suite from PRECISE-1K and iModulonDB 2.0—which curates regulatory iModulons, independently modulated gene sets derived by independent component analysis (ICA) of bacterial transcriptomes \citep{rychel2020,catoiu2024}—alongside the COLOMBOS v3.0 microarray compendium (Supplementary Table~S1). The sections that follow trace four stages of this evaluation: biophysical action geometry and direct forecasting (Sections~\ref{sec:action}--\ref{sec:shortcut}), promoter language-model stacking and genome-only inference (Section~\ref{sec:dnalm}), collapse prevention, multi-species epistasis localization, and biological rewiring discovery (Sections~\ref{sec:epistasis}--\ref{sec:rewiring}), and low-data adaptation with three transfer ceilings (Section~\ref{sec:ceilings}).

\subsection{Leak-free biophysical prompts organize stress responses without target-gene shortcuts}
\label{sec:action}

Generalizing to an unobserved stress requires an action space whose geometry mirrors physiological similarity without naming downstream genes or transcription factors. Programmatic audits confirmed zero lexical mentions of target genes, regulators, or regulons across every PGX condition prompt and external four-species protocol (Supplementary Table~S1). We then benchmarked seven candidate action encodings across conserved PGX orthogroups using linear centered kernel alignment (CKA) \citep{kornblith2019} and leave-one-stress-out nearest-neighbor retrieval (Fig.~\ref{fig:fig1}B).

Frozen scrubbed text embeddings \citep{vera2026} best aligned upstream biophysical descriptions with empirical transcriptional remodeling, achieving the top zero-shot retrieval and statistically significant pairwise distance concordance ($p = 0.047$; Fig.~\ref{fig:fig1}B). One-hot condition indicators collapsed pairwise distance concordance to zero and trailed on retrieval, while naive concatenation of uncalibrated quantitative descriptors degraded alignment because missing exposure fields were conflated with zeros. Pairing text embeddings with explicitly masked media and shock axes via an observed-overlap gate restored strong geometric alignment. These results show that scrubbed biophysical text captures broad physiological axes such as oxidative versus nutrient stress, while explicit missingness masks preserve quantitative contrast when separating basal media from acute treatments in larger compendia. Having established a leak-free action geometry, we next test whether operon-aware attention breaks pervasive basal-expression shortcuts in direct forecasting.

\subsection{Operon-aware attention breaks the basal-expression shortcut and leads direct forecasting}
\label{sec:shortcut}

\begin{figure}[!tbp]
  \centering
  \includegraphics[width=\textwidth]{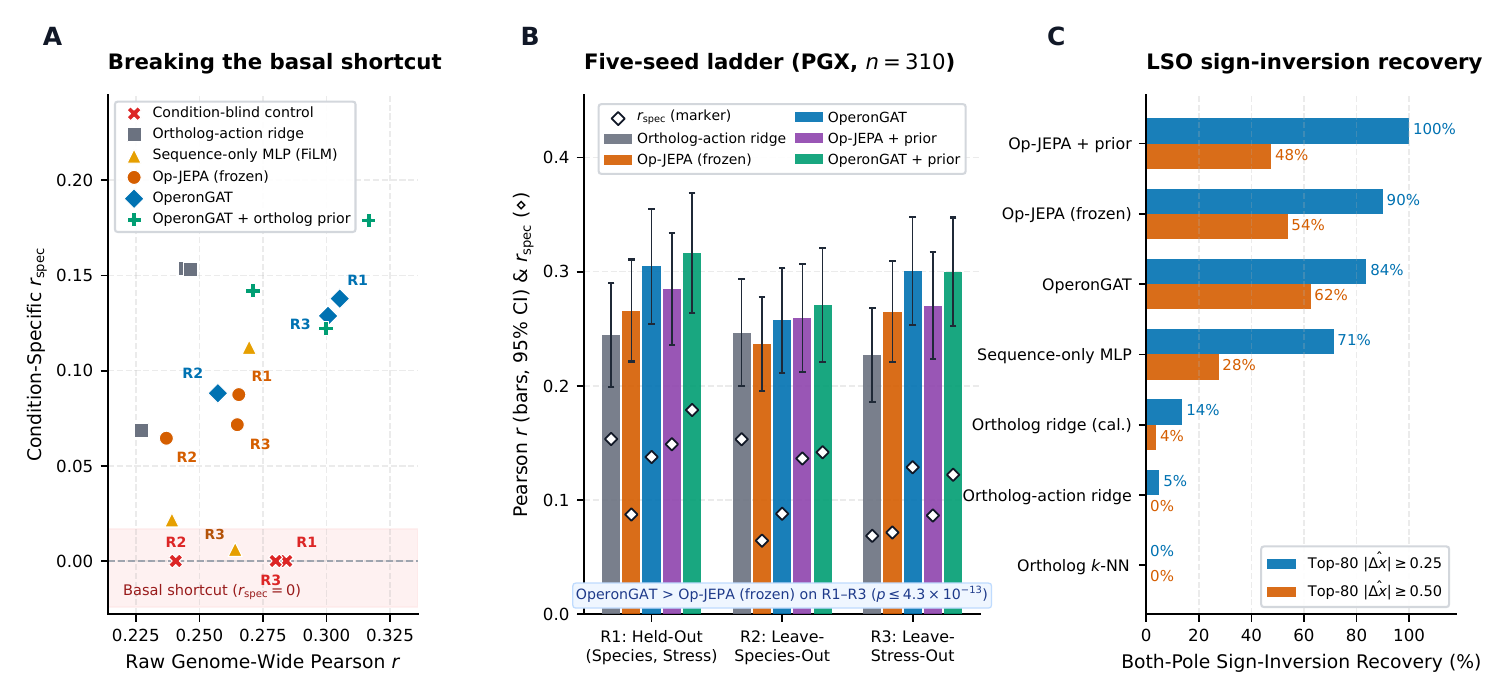}
  \caption{\textbf{Breaking the basal-expression shortcut and five-seed attribution ladder on PGX.}
  \textbf{A}, Raw correlation ($r$) versus condition-specific correlation ($\rspec$) across regimes R1--R3, contrasting the basal-shortcut band ($\rspec = 0$, red shading) against operon-aware models.
  \textbf{B}, Five-seed mean Pearson $r$ (bars, 95\% bootstrap CIs) and $\rspec$ (diamonds) across pure no-kernel models and ortholog-prior hybrids.
  \textbf{C}, Leave-species-out both-pole sign-inversion recovery across the top 80 strongly inverted orthogroups at conservative ($|\dhat| \geq 0.25$) and high-amplitude ($|\dhat| \geq 0.50$) thresholds.}
  \label{fig:fig2}
\end{figure}

Before comparing architectures, we quantified how strongly resting expression levels can inflate apparent forecasting performance. We trained a condition-blind control that receives gene sequence features, operon topology, and baseline expression $x_0$ while ignoring the environmental prompt completely. Across held-out strain-stress pairs (R1), leave-species-out across phylogenetically disjoint species complexes (R2), and leave-stress-out across unseen conditions (R3), this condition-blind control achieved substantial raw correlation while registering exactly zero condition-specific correlation (Fig.~\ref{fig:fig2}A). Uncalibrated neural baselines fell into the same trap, scoring near zero on $\rspec$ whenever tested on unseen species or stresses (Table~\ref{tab:tab1}).

Combining a centered-residual prediction head with control-anchored action modulation eliminated this shortcut across all three regimes (Fig.~\ref{fig:fig2}B, Table~\ref{tab:tab1}). Across five random seeds in the pure no-kernel tier—without orthogroup-ID lookup tables—supervised OperonGAT led direct forecasting across held-out pairs, unseen species, and unseen stresses. At exact parameter parity, OperonGAT significantly outperformed frozen Op-JEPA on both raw and condition-specific correlation in every regime ($p < 10^{-12}$). It also beat the linear ortholog-action ridge baseline on raw correlation across all regimes ($p < 0.03$). Appending a leakage-free ortholog-kernel prior further lifted accuracy on held-out pairs and unseen species, while leaving unseen-stress accuracy unchanged because ortholog averages cannot extrapolate to an unmeasured perturbation.

\begin{table}[!tbp]
\centering
\caption{\textbf{Five-seed attribution ladder across PGX zero-leakage regimes ($n = 310$ strain-stress pairs).}
Each metric occupies a dedicated column. Uncalibrated RMSE is reported alongside raw Pearson $r$, condition-specific $\rspec$, and mean pre-projector effective rank ($\erank$, max 64) across regimes R1 (held-out pairs), R2 (leave-species-out), and R3 (leave-stress-out). Bold denotes the best pure no-kernel model in each column.}
\label{tab:tab1}
\footnotesize
\setlength{\tabcolsep}{3.0pt}
\begin{tabular}{@{}lrrrrrrrrrr@{}}
\toprule
 & \multicolumn{3}{c}{\textbf{R1: Held-out pair}} & \multicolumn{3}{c}{\textbf{R2: Leave-species-out}} & \multicolumn{3}{c}{\textbf{R3: Leave-stress-out}} & \textbf{Mean} \\
\cmidrule(lr){2-4}\cmidrule(lr){5-7}\cmidrule(lr){8-10}
\textbf{Model} & $r$ & $\rspec$ & RMSE & $r$ & $\rspec$ & RMSE & $r$ & $\rspec$ & RMSE & $\erank$ \\
\midrule
\multicolumn{11}{@{}l}{\textit{Linear and legacy baselines}} \\
Ortholog $k$-NN & 0.236 & 0.200 & 0.968 & 0.173 & 0.149 & 0.987 & 0.270 & 0.017 & 0.972 & --- \\
Ortholog-action ridge & 0.245 & 0.154 & 0.990 & 0.246 & 0.153 & 0.994 & 0.227 & 0.069 & 0.986 & --- \\
Sequence-only MLP (FiLM) & 0.270 & 0.112 & 0.954 & 0.239 & 0.022 & 0.969 & 0.264 & 0.006 & 0.977 & --- \\
Baseline JEPA (unregularized) & 0.257 & $-0.007$ & 0.972 & 0.230 & $-0.008$ & 0.981 & 0.252 & $-0.009$ & 0.977 & 10.3 \\
\midrule
\multicolumn{11}{@{}l}{\textit{Pure no-kernel operon models (350,747 active parameters)}} \\
Op-JEPA (frozen) & 0.266 & 0.087 & 0.974 & 0.237 & 0.065 & 0.988 & 0.265 & 0.072 & 0.973 & \textbf{38.8} \\
OperonGAT (supervised) & \textbf{0.305} & \textbf{0.138} & \textbf{0.953} & \textbf{0.257} & \textbf{0.088} & \textbf{0.975} & \textbf{0.301} & \textbf{0.129} & \textbf{0.954} & 35.6 \\
\midrule
\multicolumn{11}{@{}l}{\textit{Ortholog-prior hybrid models}} \\
Op-JEPA + ortholog prior & 0.285 & 0.149 & 0.966 & 0.260 & 0.136 & 0.978 & 0.270 & 0.086 & 0.972 & 38.5 \\
OperonGAT + ortholog prior & 0.317 & 0.179 & 0.947 & 0.271 & 0.142 & 0.968 & 0.300 & 0.122 & 0.956 & 30.4 \\
\bottomrule
\end{tabular}
\end{table}

Stratifying leave-species-out predictions by evolutionary conservation exposes why explicit operon topology matters biologically (Fig.~\ref{fig:fig2}C). Linear ortholog models perform well on conserved-synteny genes by copying training-set orthogroup averages, yet fail almost completely whenever an orthogroup reverses its regulatory sign between bacterial lineages. Across the top 80 strongly sign-inverted orthogroups in PGX, ortholog $k$-NN recovered zero both-pole inversions and ortholog-action ridge recovered almost none, whereas both OperonGAT and frozen Op-JEPA recovered the majority of cross-species sign reversals even at the stricter amplitude cutoff. Without access to orthogroup lookup tables, message passing over polycistronic neighbors allows both graph architectures to predict opposite stress directions for homologous proteins housed in different operons. Next, we ask whether modern bacterial DNA promoter language models already subsume this operon signal or whether graph message passing remains complementary.

\subsection{Operon graphs augment promoter language models and retain 74\% accuracy without baseline RNA-seq}
\label{sec:dnalm}

\begin{figure}[!tbp]
  \centering
  \includegraphics[width=\textwidth]{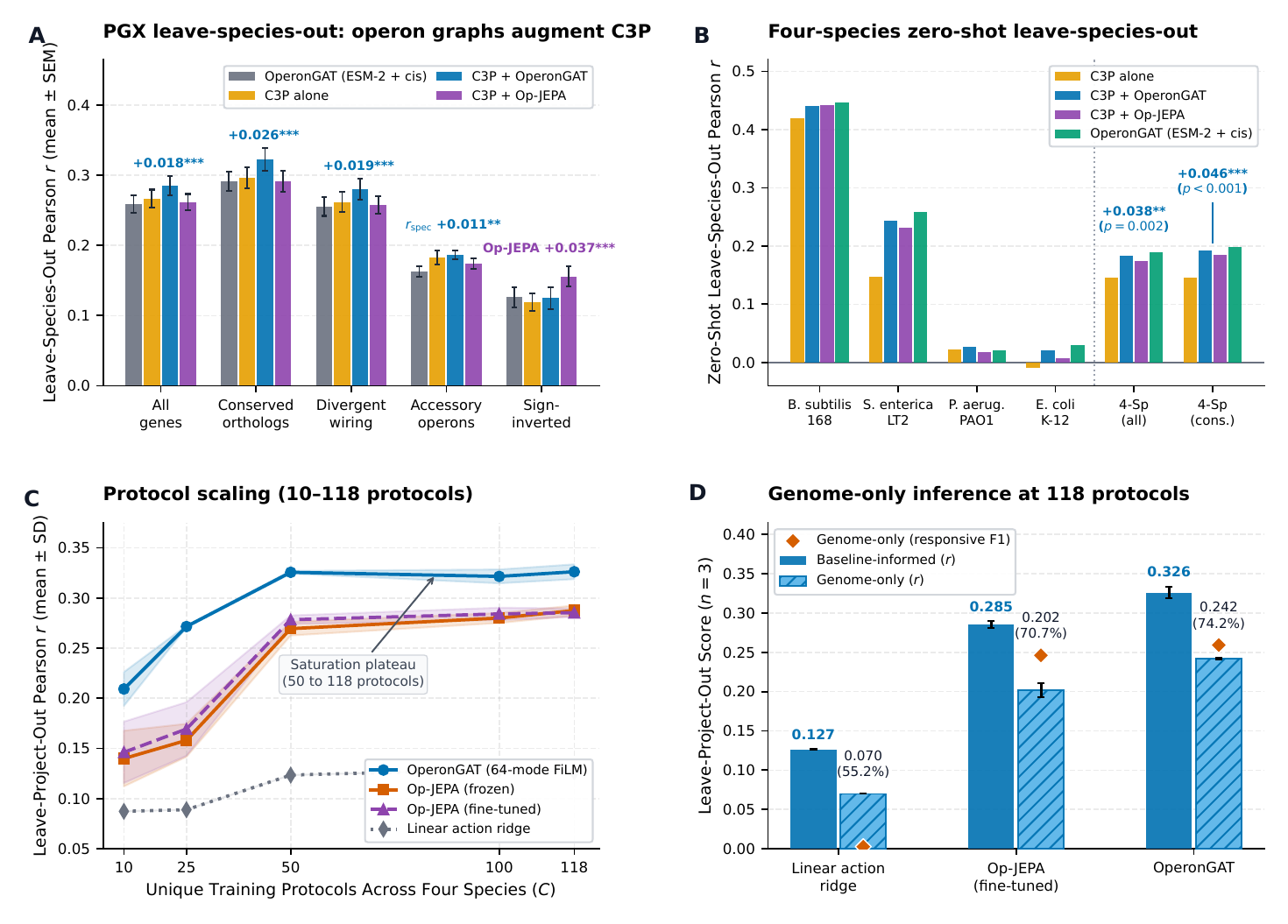}
  \caption{\textbf{Operon graphs augment promoter language models, scale with protocol diversity, and retain accuracy without baseline RNA-seq.}
  \textbf{A}, PGX leave-species-out Pearson $r$ across five evolutionary strata (mean $\pm$ SEM; asterisks mark paired Wilcoxon significance vs.\ C3P alone).
  \textbf{B}, Zero-shot four-species leave-species-out Pearson $r$ per target species and pooled across all genes and conserved orthologs.
  \textbf{C}, Four-species leave-project-out scaling from 10 to 118 unique training protocols (mean $\pm$ SD across seeds).
  \textbf{D}, Baseline-informed (solid) versus genome-only (hatched) correlation and responsive-gene F1 (diamonds) at 118 protocols.}
  \label{fig:fig3}
\end{figure}

Pretrained bacterial promoter language models learn rich cis-regulatory grammar from millions of prokaryotic upstream sequences, raising the question of whether explicit operon graphs are still needed once strong promoter embeddings are supplied. To test this directly, we paired frozen embeddings from the 25M-parameter bacterial promoter model Contrastive Promoter--Protein Pretraining (C3P) \citep{dufault2026} with either a standalone per-gene readout (C3P alone) or our operon graph heads across both PGX and the four-species external validation suite (Fig.~\ref{fig:fig3}A--B, Table~\ref{tab:tab2}).

Across held-out PGX species complexes, stacking supervised OperonGAT on top of frozen C3P significantly improved forecasting accuracy over C3P alone on all genes, conserved orthologs, and divergent-wiring orthologs (all $p < 0.001$; Table~\ref{tab:tab2}), while also raising condition-specific correlation on species-specific accessory operons ($p = 0.001$). Fine-tuned C3P + Op-JEPA trailed slightly on global correlation yet produced the largest improvement on sign-inverted orthologs ($p < 0.001$). On the harder zero-shot four-species leave-species-out test spanning \textit{E. coli}, \textit{P. aeruginosa}, \textit{B. subtilis}, and \textit{S. enterica}, operon message passing added an even larger cross-species boost over C3P alone across all genes ($p = 0.002$) and conserved orthologs ($p < 0.001$). By contrast, within-species leave-project-out evaluation—where the target genome's promoters are already observed during training—showed parity between C3P alone and C3P + OperonGAT. This contrast defines a clear boundary: operon graphs contribute most strongly when generalizing to newly sequenced genomes rather than rescoring already-seen promoters.

\begin{table}[!tbp]
\centering
\caption{\textbf{Operon-graph stacking on top of frozen C3P bacterial promoter embeddings.}
Values report mean Pearson $r$ ($\pm$ SD across fold-seed or species-seed replicates) and two-sided paired Wilcoxon $p$-values versus C3P alone. Pre-projector effective rank remained healthy across all runs (C3P alone: 29.8--33.4; C3P + OperonGAT: 45.6--48.5; C3P + Op-JEPA: 38.7--40.7). Bold indicates statistically significant gains ($p < 0.05$).}
\label{tab:tab2}
\scriptsize
\setlength{\tabcolsep}{2.0pt}
\begin{tabular}{@{}llccccc@{}}
\toprule
\textbf{Benchmark} & \textbf{Gene stratum} & \textbf{C3P alone} & \textbf{C3P +} & \textbf{$\Delta r$ ($p$)} & \textbf{C3P +} & \textbf{$\Delta r$ ($p$)} \\
 & & & \textbf{OperonGAT} & & \textbf{Op-JEPA} & \\
\midrule
\multirow{5}{*}{\begin{tabular}{@{}l@{}}PGX LSO\\($n=18$)\end{tabular}}
 & All genes & $0.267 \pm 0.054$ & $\mathbf{0.285 \pm 0.058}$ & $\mathbf{+0.018}$ ($1.1{\times}10^{-4}$) & $0.262 \pm 0.049$ & $-0.005$ ($0.090$) \\
 & Conserved & $0.297 \pm 0.064$ & $\mathbf{0.323 \pm 0.070}$ & $\mathbf{+0.026}$ ($1.1{\times}10^{-4}$) & $0.292 \pm 0.062$ & $-0.005$ ($0.325$) \\
 & Divergent wiring & $0.262 \pm 0.060$ & $\mathbf{0.281 \pm 0.064}$ & $\mathbf{+0.019}$ ($2.3{\times}10^{-5}$) & $0.258 \pm 0.053$ & $-0.004$ ($0.154$) \\
 & Accessory & $0.183 \pm 0.042$ & $0.187 \pm 0.028$ & $+0.004$ ($0.442$)$^{\dagger}$ & $0.174 \pm 0.030$ & $-0.009$ ($0.108$) \\
 & Sign-inverted & $0.119 \pm 0.053$ & $0.125 \pm 0.065$ & $+0.006$ ($0.246$) & $\mathbf{0.156 \pm 0.062}$ & $\mathbf{+0.037}$ ($1.5{\times}10^{-5}$) \\
\midrule
\multirow{3}{*}{\begin{tabular}{@{}l@{}}4-Sp LSO\\($n=12$)\end{tabular}}
 & All genes & $0.145 \pm 0.177$ & $\mathbf{0.183 \pm 0.182}$ & $\mathbf{+0.038}$ ($0.002$) & $\mathbf{0.175 \pm 0.186}$ & $\mathbf{+0.030}$ ($0.009$) \\
 & Conserved & $0.146 \pm 0.180$ & $\mathbf{0.192 \pm 0.183}$ & $\mathbf{+0.046}$ ($9.8{\times}10^{-4}$) & $\mathbf{0.185 \pm 0.186}$ & $\mathbf{+0.039}$ ($0.007$) \\
 & Diverg./acc. & $0.144 \pm 0.174$ & $\mathbf{0.167 \pm 0.179}$ & $\mathbf{+0.023}$ ($0.016$) & $0.152 \pm 0.188$ & $+0.008$ ($0.470$) \\
\midrule
\begin{tabular}{@{}l@{}}4-Sp LPO\\($n=3$)\end{tabular} & All genes & $0.333 \pm 0.004$ & $0.331 \pm 0.001$ & $-0.002$ ($0.750$) & $0.304 \pm 0.006$ & $-0.029$ ($0.250$) \\
\bottomrule
\end{tabular}
\par\vspace{3pt}
\parbox{\textwidth}{\scriptsize $^{\dagger}$On species-specific accessory operons in PGX LSO, C3P + OperonGAT significantly raised condition-specific correlation ($\rspec = 0.087$ vs.\ $0.076$, $p = 0.001$).}
\end{table}

We next examined how forecasting scales with training protocol diversity and whether predictions remain useful when unstressed baseline RNA-seq ($x_0$) is completely absent, matching real-world inference on newly assembled genomes. On the four-species leave-project-out benchmark, OperonGAT climbed steeply up to 50 training protocols before entering a saturation plateau through 118 protocols, remaining consistently ahead of both Op-JEPA and linear action ridge (Fig.~\ref{fig:fig3}C). When baseline expression $x_0$ was withheld entirely, linear ridge collapsed to near-zero responsive-gene detection, whereas OperonGAT retained 74.2\% of its baseline-informed correlation and fine-tuned Op-JEPA retained 70.7\%, both maintaining substantial responsive-gene F1 (Fig.~\ref{fig:fig3}D). Sequence and operon structure alone therefore carry strong stress-response signal without baseline transcriptomics. While supervised OperonGAT clearly leads direct forecasting, we next investigate whether self-supervised Op-JEPA gains an edge on representation-driven tasks such as collapse resistance and epistasis detection.

\subsection{Self-supervised world models prevent rank collapse and localize transcriptional epistasis across three species}
\label{sec:epistasis}

\begin{figure}[!tbp]
  \centering
  \includegraphics[width=\textwidth]{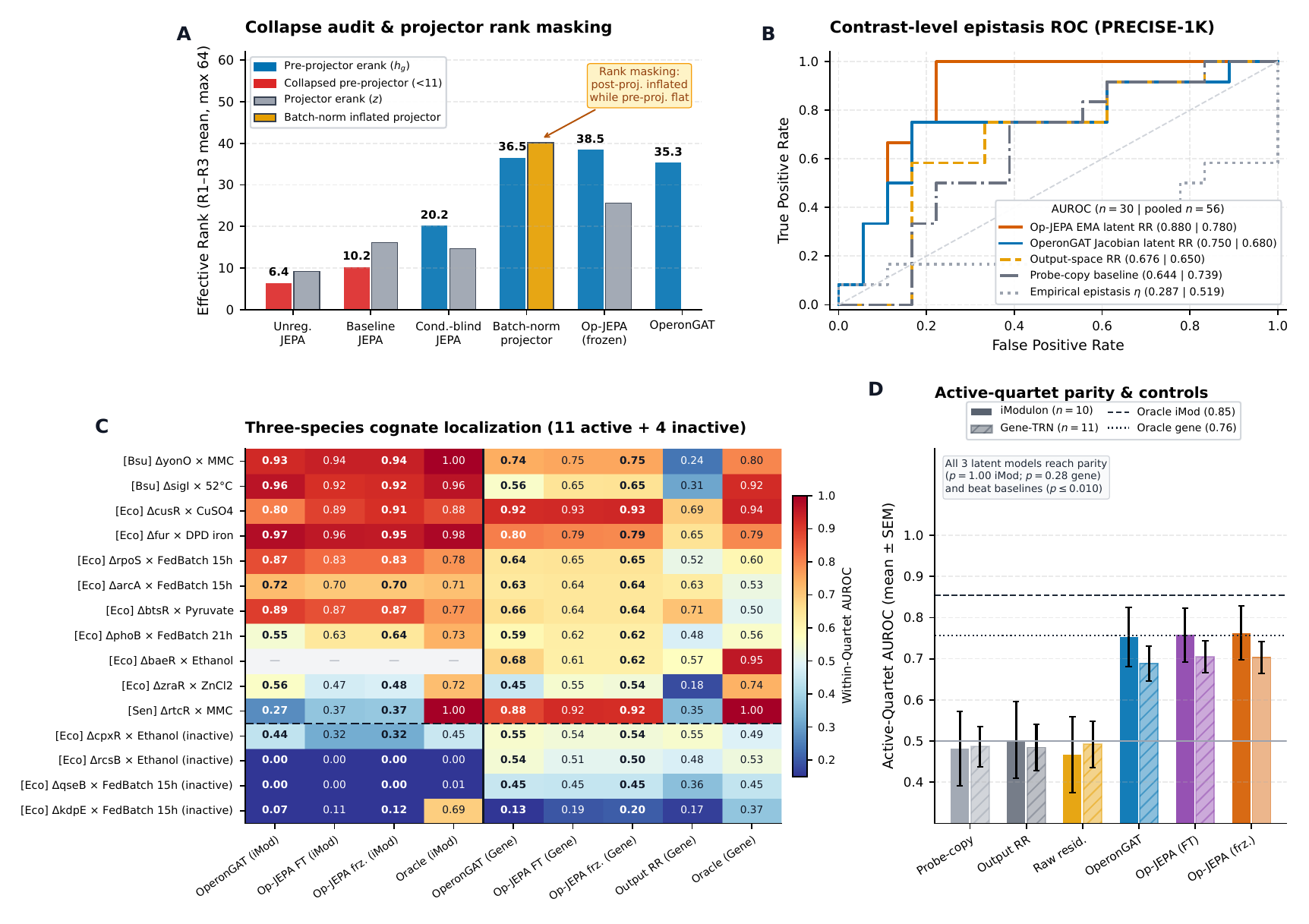}
  \caption{\textbf{Representation collapse audit, contrast-level epistasis detection, and three-species regulon localization.}
  \textbf{A}, Mean pre-projector ($\erank$ of $h_g$) versus post-projector ($\erank$ of $z$) effective rank across PGX regimes R1--R3, highlighting rank collapse (red) and batch-norm rank masking (amber).
  \textbf{B}, ROC curves separating epistatic $\Delta\text{TF} \times \text{stress}$ contrasts ($n = 12$) from additive context shifts ($n = 18$) in PRECISE-1K, with pooled AUROC including COLOMBOS controls ($n = 56$) listed in the legend.
  \textbf{C}, Within-quartet AUROC heatmap across 11 active and 4 inactive $\Delta\text{TF} \times \text{stress}$ quartets spanning \textit{B. subtilis} (Bsu), \textit{E. coli} (Eco), and \textit{S. enterica} (Sen).
  \textbf{D}, Active-quartet summary AUROC (mean $\pm$ SEM) comparing latent operon models against baseline controls and empirical oracle ceilings (dashed/dotted lines).}
  \label{fig:fig4}
\end{figure}

Self-supervised joint-embedding models trained on compact perturbation datasets are prone to silent dimensional collapse, where the encoder compresses biological states into a low-rank subspace while normalization layers inside a nonlinear projector mask the collapse \citep{bardes2021,sun2026,xu2026}. Auditing pre-projector effective rank ($\erank$ of the 64-dimensional operon-graph representation $h_g$) directly exposed this failure mode (Fig.~\ref{fig:fig4}A, Supplementary Table~S2). Unregularized JEPA collapsed below rank 11 across PGX regimes, and adding batch normalization to the projector artificially inflated post-projector rank without expanding the upstream encoder. Pairing contrastive alignment with supply-and-demand rank regularization (SADL) and a hinge-variance floor eliminated this artifact, sustaining high pre-projector effective rank across both PGX and the four-species suite.

With a non-collapsed latent geometry in place, we tested whether Op-JEPA supports zero-shot counterfactual reasoning about genetic-by-environment epistasis. Under recent counterfactual world-model theory \citep{balestriero2026}, if a transcription-factor deletion ($\Delta\text{TF}$) and an environmental stress act additively, reusing the wild-type probe latent residual predicts the double-perturbation state accurately; when the deleted regulator mediates that stress response, latent residual reuse fails in proportion to the epistatic disruption. Across external PRECISE-1K contrasts separating epistatic $\Delta\text{TF} \times \text{stress}$ quartets from additive context shifts, Op-JEPA's EMA-target latent residual reuse led all methods ($p < 0.001$; Fig.~\ref{fig:fig4}B), outperforming supervised OperonGAT's Jacobian-inverted latent reuse, output-space residual reuse, probe-copy, and empirical non-additivity. Op-JEPA likewise remained the top discriminator when pooled with cross-laboratory COLOMBOS controls ($p = 0.003$).

We next posed a finer mechanistic question: within each epistatic quartet, can models trained strictly on wild-type environmental shifts pinpoint \textit{which specific regulatory iModulons and target genes} were disrupted by the unseen deletion? Across \textit{E. coli} K-12, \textit{B. subtilis} 168, and \textit{S. enterica} LT2, we evaluated 19 candidate four-corner $\Delta\text{TF} \times \text{stress}$ quartets—18 with curated iModulon compendium links (Supplementary Table~S1) plus \textit{E. coli} $\Delta\text{baeR}$, which carries curated gene-level regulatory targets only. Fifteen quartets have complete curated regulon annotations—11 empirically active (10 with cognate iModulons and all 11 with gene-level targets) and 4 inactive specificity controls—while four lack curated cognate regulons. On the active quartets, all three latent operon models localized cognate regulons accurately and reached statistical parity with one another (Fig.~\ref{fig:fig4}C--D, Table~\ref{tab:tab3}). Every latent model significantly beat output-space residual reuse, probe-copy, raw expression residuals, and background-whitened residuals (all $p \leq 0.020$).

\begin{table}[!tbp]
\centering
\caption{\textbf{Three-species $\Delta\text{TF} \times \text{stress}$ cognate regulon localization across \textit{E. coli} K-12, \textit{B. subtilis} 168, and \textit{S. enterica} LT2.}
Values report mean $\pm$ SD within-quartet AUROC across the 15 quartets with complete curated regulon annotations (from 19 candidate quartets total: 18 with curated iModulon compendium links in Supplementary Table~S1 plus \textit{E. coli} $\Delta\text{baeR}$ with gene-level regulatory targets only; 4 candidate quartets lack curated cognate regulons). Active quartets have empirically engaged cognate regulons ($n = 10$ with cognate iModulons; $n = 11$ with curated gene-TRN targets); inactive quartets ($n = 4$) serve as specificity controls. Two-sided paired Wilcoxon $p$-values compare each method against Op-JEPA (frozen) on active quartets.}
\label{tab:tab3}
\scriptsize
\setlength{\tabcolsep}{4.0pt}
\begin{tabular}{@{}lcccccc@{}}
\toprule
 & \multicolumn{2}{c}{\textbf{Active quartets}} & \multicolumn{2}{c}{\textbf{Inactive controls ($n=4$)}} & \multicolumn{2}{c}{\textbf{$p$ vs.\ Op-JEPA (frz.)}} \\
\cmidrule(lr){2-3}\cmidrule(lr){4-5}\cmidrule(lr){6-7}
\textbf{Localization method} & \textbf{iMod ($n=10$)} & \textbf{Gene ($n=11$)} & \textbf{iMod} & \textbf{Gene} & \textbf{iMod} & \textbf{Gene} \\
\midrule
Op-JEPA (frozen) & $\mathbf{0.762 \pm 0.207}$ & $0.704 \pm 0.128$ & $0.111 \pm 0.151$ & $0.423 \pm 0.151$ & --- & --- \\
Op-JEPA (fine-tuned) & $0.758 \pm 0.207$ & $\mathbf{0.705 \pm 0.127}$ & $0.108 \pm 0.152$ & $0.421 \pm 0.156$ & $0.098$ & $0.765$ \\
OperonGAT (supervised) & $0.753 \pm 0.229$ & $0.689 \pm 0.140$ & $0.128 \pm 0.211$ & $0.421 \pm 0.197$ & $1.000$ & $0.278$ \\
\midrule
Output-space residual reuse & $0.503 \pm 0.295$ & $0.484 \pm 0.187$ & $0.186 \pm 0.193$ & $0.389 \pm 0.169$ & $0.010$ & $0.005$ \\
Probe-copy baseline & $0.482 \pm 0.287$ & $0.487 \pm 0.162$ & $0.189 \pm 0.214$ & $0.393 \pm 0.150$ & $0.010$ & $0.005$ \\
Raw expression residual & $0.467 \pm 0.291$ & $0.492 \pm 0.187$ & $0.178 \pm 0.215$ & $0.351 \pm 0.175$ & $0.010$ & $0.005$ \\
Whitened expression residual & $0.492 \pm 0.242$ & $0.412 \pm 0.202$ & $0.164 \pm 0.124$ & $0.331 \pm 0.142$ & $0.020$ & $0.007$ \\
\midrule
Empirical oracle ceiling & $0.854 \pm 0.124$ & $0.757 \pm 0.185$ & $0.288 \pm 0.341$ & $0.458 \pm 0.069$ & --- & --- \\
\bottomrule
\end{tabular}
\end{table}

Examining individual quartets highlights how this zero-shot latent geometry tracks concrete regulatory biology across phyla (Fig.~\ref{fig:fig4}C). In \textit{E. coli}, probe-coupled latent residuals sharply localized iron-starvation derepression when deleting \textit{fur} under 2,2'-dipyridyl and copper-efflux collapse when deleting \textit{cusR} under copper sulfate, approaching the empirical four-corner oracle ceiling. Across Gram-positive and Gram-negative lineages, the same wild-type-trained representations pinpointed heat-shock sigma-factor disruption in \textit{B. subtilis} $\Delta\text{sigI}$ at elevated temperature as well as mitomycin C DNA cross-linking repair in both \textit{B. subtilis} $\Delta\text{yonO}$ and \textit{S. enterica} $\Delta\text{rtcR}$. Confirming specificity, on all four inactive negative controls—such as $\Delta\text{rcsB}$ under ethanol or $\Delta\text{qseB}$ in fed-batch culture—localization dropped well below chance (Table~\ref{tab:tab3}), showing that the score reacts to genuine regulatory engagement rather than static gene-set bias. Independent linear probing of observed latent states across the four-species suite further showed positive leave-project-out alignment with curated iModulons in \textit{S. enterica} LT2 and \textit{E. coli} K-12, whereas collapsed unregularized JEPA failed (Supplementary Table~S4). Having verified that latent operon geometry captures transcriptional regulation, we now dissect how operon wiring drives evolutionary sign inversions and reveals uncharacterized stress modules.

\subsection{Operon context explains evolutionary sign inversions and prioritizes uncharacterized stress operons}
\label{sec:rewiring}

\begin{figure}[!tbp]
  \centering
  \includegraphics[width=\textwidth]{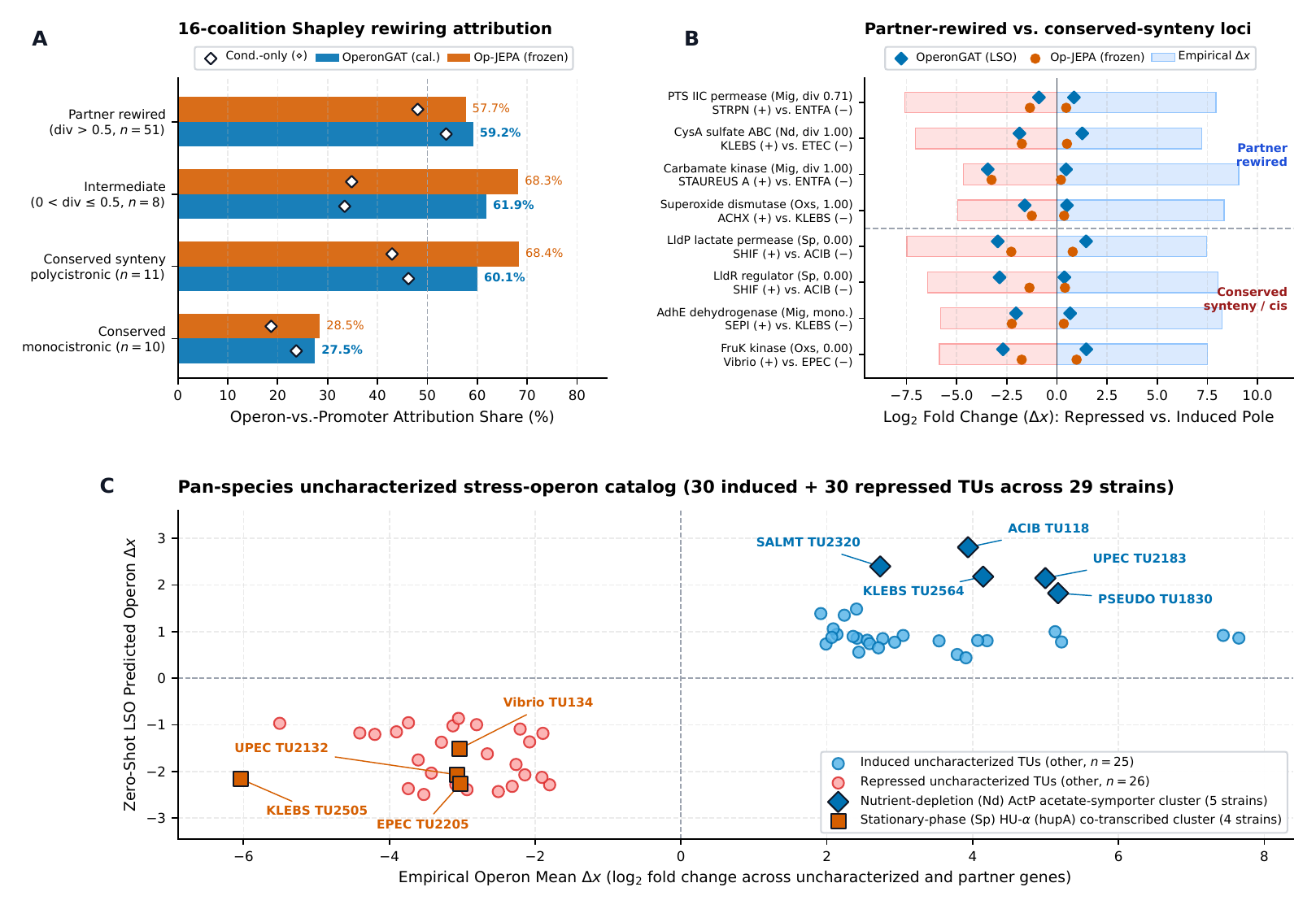}
  \caption{\textbf{Mechanistic attribution of evolutionary sign inversions and discovery of uncharacterized stress operons.}
  \textbf{A}, Exact 16-coalition Shapley operon-versus-promoter attribution share across 80 leave-species-out sign-inverted orthogroups, stratified by partner divergence (diamonds mark condition-only attribution; partner-rewired vs.\ conserved-synteny $n = 21$: OperonGAT $p = 0.040$, Op-JEPA $p = 0.14$; baseline $x_0$ accounts for 62\%--67\% of total predicted swing).
  \textbf{B}, Eight representative sign-inverted loci comparing empirical $\log_2$ fold changes (shaded bars) against leave-species-out predictions from OperonGAT (diamonds) and Op-JEPA (circles).
  \textbf{C}, Zero-shot leave-species-out catalog of 60 uncharacterized transcriptional units across 29 PGX strains, highlighting recurring multi-strain \textit{actP} (diamonds) and \textit{hupA} (squares) modules.}
  \label{fig:fig5}
\end{figure}

When homologous genes in two bacterial species respond in opposite directions to the same environmental stress, does the model attribute that reversal to chromosomal operon rewiring, proximal promoter divergence, or resting expression state? We answered this with exact 16-coalition Shapley attributions \citep{lundberg2017} across the 80 strongest leave-species-out sign-inverted orthogroups in PGX, stratified by operon partner divergence (Fig.~\ref{fig:fig5}A). Baseline expression $x_0$ accounted for roughly two-thirds of the total predicted cross-species swing in both architectures, underscoring why genome-only benchmarks are essential. Within the remaining sequence-and-structure channels, however, OperonGAT shifted attribution significantly toward operon context on partner-rewired loci compared with conserved-synteny loci ($p = 0.040$), with frozen Op-JEPA moving in the same direction ($p = 0.14$).

Individual orthogroups illustrate both evolutionary mechanisms in action (Fig.~\ref{fig:fig5}B). Among partner-rewired loci whose flanking operon neighbors diverged across lineages, both graph models correctly predicted opposing leave-species-out responses for the sulfate ABC transporter ATPase CysA under nutrient depletion, a PTS mannose/fructose permease subunit and carbamate kinase under microaerobiosis, and superoxide dismutase under oxidative stress. Among conserved-synteny loci whose genomic neighborhoods stayed intact, the models instead drew on promoter and baseline cues to invert co-transcribed L-lactate utilization genes (\textit{lldP} and \textit{lldR} in stationary phase), monocistronic alcohol dehydrogenase (\textit{adhE}) under microaerobiosis, and 1-phosphofructokinase (\textit{fruK}) under oxidative stress.

Applying this leave-species-out operon model across all 29 PGX strains yielded a zero-shot discovery catalog of 60 strongly responsive transcriptional units pairing uncharacterized hypothetical proteins with annotated operon partners (Fig.~\ref{fig:fig5}C). Two conserved pan-species modules recurred across multiple held-out lineages. Under nutrient depletion, five Gammaproteobacteria strains—using the PGX alphanumeric strain codes (PSEUDO, ACIB, KLEBS, UPEC, and SALMT)—strongly co-induced uncharacterized coding sequences embedded directly inside cation/acetate symporter (\textit{actP}) operons, and zero-shot predictions recovered induction in every strain. Conversely, in stationary phase, four strains—using the PGX alphanumeric strain codes (UPEC, KLEBS, EPEC, and Vibrio)—co-repressed uncharacterized genes co-transcribed with the nucleoid-associated architectural protein HU-$\alpha$ (\textit{hupA}), again accurately anticipated without seeing those species during training. These conserved operons nominate concrete uncharacterized genes coupled to starvation acetate scavenging and growth-arrest nucleoid remodeling. Finally, we probe the limits of transfer across species, compendia, condition combinations, and expression platforms.

\subsection{Low-data adaptation and three empirical ceilings define current boundaries}
\label{sec:ceilings}

\begin{figure}[!tbp]
  \centering
  \includegraphics[width=\textwidth]{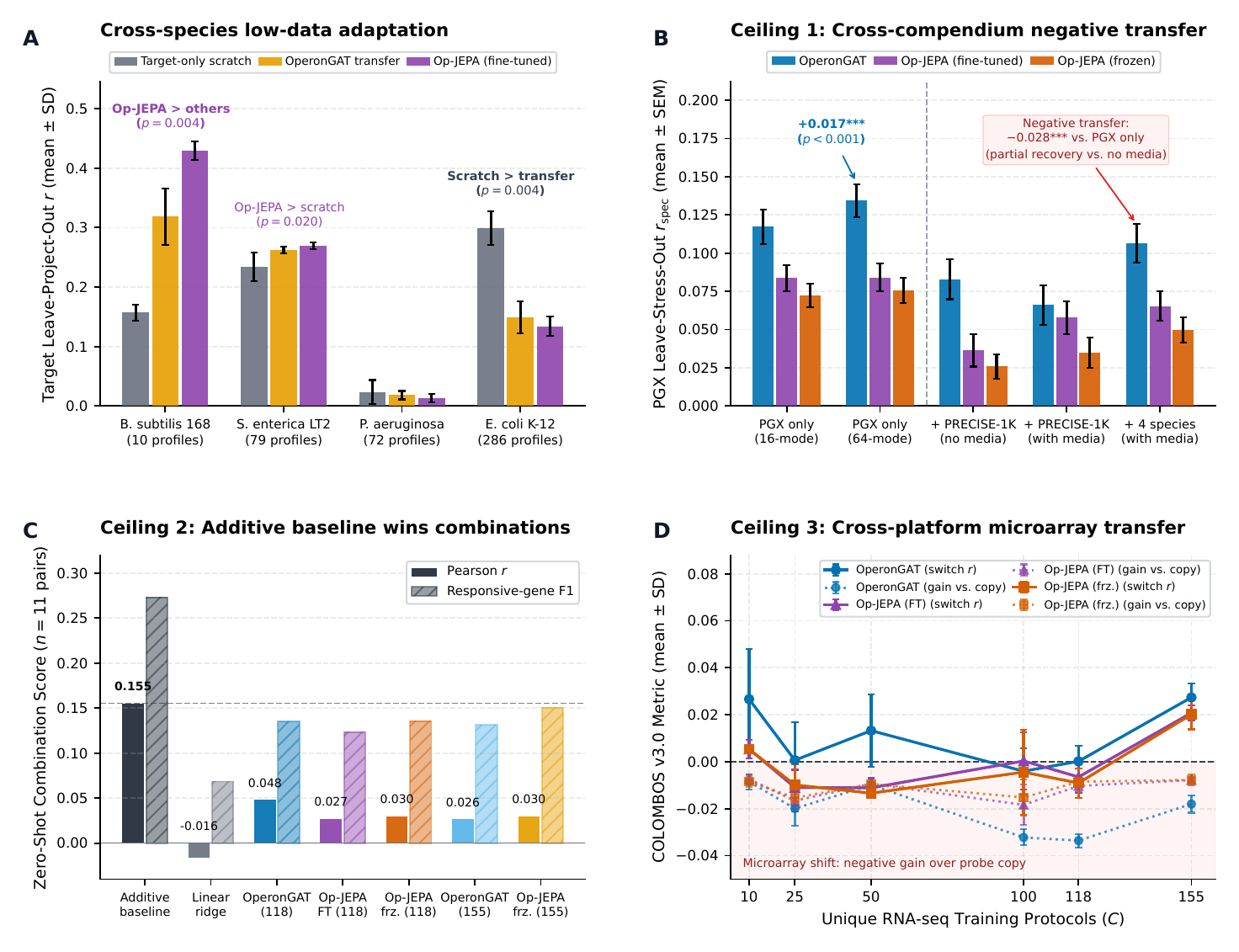}
  \caption{\textbf{Cross-species low-data adaptation and three empirical transfer ceilings.}
  \textbf{A}, Low-data adaptation across four target species (mean $\pm$ SD across fraction-seed runs), comparing fine-tuned Op-JEPA, supervised OperonGAT transfer, and target-only scratch training.
  \textbf{B}, Ceiling 1: PGX leave-stress-out $\rspec$ across action capacities and multi-compendium pooling arms.
  \textbf{C}, Ceiling 2: zero-shot prediction on 11 held-out media-treatment combinations versus a parameter-free additive baseline.
  \textbf{D}, Ceiling 3: cross-platform transfer from RNA-seq training protocols to COLOMBOS v3.0 microarrays (switch correlation and gain vs.\ probe copy).}
  \label{fig:fig6}
\end{figure}

Our final experiments asked when self-supervised pretraining genuinely helps cross-species transfer—and where current operon models still break down (Fig.~\ref{fig:fig6}, Table~\ref{tab:tab4}). In cross-species low-data adaptation (pretraining on three species and adapting on subsets of the fourth species' training projects), a clear data-regime boundary emerged (Fig.~\ref{fig:fig6}A). On data-scarce \textit{B. subtilis} 168—which has only 10 training profiles in total—fine-tuned Op-JEPA outperformed both supervised three-species OperonGAT transfer and target-only training from scratch ($p = 0.004$ for both). On intermediate-sized \textit{S. enterica} LT2, Op-JEPA again beat training from scratch ($p = 0.020$). On data-rich \textit{E. coli} K-12, however, training OperonGAT directly from scratch decisively outperformed both cross-species transfer arms ($p = 0.004$), while \textit{P. aeruginosa} PAO1 remained near zero across every arm. Self-supervised pretraining therefore delivers its clearest advantage when target-species transcriptomes are scarce, whereas abundant same-species data favor direct supervised fitting.

Beyond data scarcity, three empirical ceilings persisted across every architecture we evaluated (Fig.~\ref{fig:fig6}B--D, Table~\ref{tab:tab4}):

\begin{itemize}
  \item \textbf{Ceiling 1: Cross-compendium negative transfer.} Upgrading OperonGAT's action decoder to 64 FiLM modes significantly improved leave-stress-out $\rspec$ within PGX ($p < 0.001$; Table~\ref{tab:tab4}). Yet pooling external RNA-seq compendia into PGX training systematically degraded stress specificity—even when explicit basal-media descriptors were included across all four external species ($p < 0.001$ vs.\ PGX alone). Divergent reference-control baselines, growth-phase definitions, and normalization pipelines across compendia dilute target-compendium contrast rather than reinforcing it. Consistent with this boundary, while observed-state latents aligned positively with curated iModulons in \textit{S. enterica} LT2 and \textit{E. coli} K-12, action-predicted latent trajectories yielded negative leave-project-out $R^2$ across all four species (Supplementary Table~S4).
  \item \textbf{Ceiling 2: Additive dominance on held-out media-treatment combinations.} Across 11 unseen combinations whose basal medium and acute treatment each appeared separately in training, a parameter-free additive baseline that sums the empirical single-factor shifts outperformed every neural model on correlation and responsive-gene F1 at both protocol scales (Table~\ref{tab:tab4}, Panel~B). Standard FiLM action conditioning overfits observed condition tuples and lacks an explicit compositional inductive bias toward additivity.
  \item \textbf{Ceiling 3: Cross-platform RNA-seq-to-microarray shift.} Scaling RNA-seq training diversity up to 155 protocols never achieved positive cross-platform generalization on shared-reference COLOMBOS v3.0 microarray contrasts (Table~\ref{tab:tab4}, Panel~C). Switch correlations hovered near zero and gain over the trivial probe-copy baseline remained strictly negative throughout, reflecting hybridization saturation and dynamic-range compression that additional RNA-seq protocols alone cannot bridge.
\end{itemize}

\begin{table}[!tbp]
\centering
\caption{\textbf{Quantitative summary of the three empirical transfer ceilings.}
Models are organized as rows within each ceiling block so every column reports a single metric (mean $\pm$ SD across seeds or folds). All runs maintained healthy pre-projector effective rank ($\erank = 36.4$--$48.0$).}
\label{tab:tab4}
\scriptsize
\setlength{\tabcolsep}{1.9pt}
\begin{tabular}{@{}llcccc@{}}
\toprule
\rowcolor{gray!8}\multicolumn{6}{@{}l@{}}{\textbf{Panel A. Ceiling 1: Cross-compendium transfer on PGX leave-stress-out ($n = 33$ stress-seed pairs)}} \\
\midrule
\textbf{Training arm} & \textbf{Model} & \textbf{Pearson $r$} & \textbf{$\rspec$} & \textbf{RMSE} & \textbf{Pre-proj.\ $\erank$} \\
\midrule
PGX only (16-mode) & OperonGAT & $0.292 \pm 0.053$ & $0.117 \pm 0.065$ & $0.989 \pm 0.184$ & $44.2 \pm 0.6$ \\
PGX only (64-mode FiLM) & OperonGAT & $\mathbf{0.291 \pm 0.054}$ & $\mathbf{0.134 \pm 0.062}$ & $\mathbf{0.983 \pm 0.187}$ & $43.5 \pm 0.5$ \\
PGX + PRECISE-1K (no media) & OperonGAT & $0.279 \pm 0.054$ & $0.083 \pm 0.076$ & $1.025 \pm 0.169$ & $45.5 \pm 0.7$ \\
PGX + 4 species (with media) & OperonGAT & $0.279 \pm 0.054$ & $0.106 \pm 0.072$ & $1.025 \pm 0.172$ & $42.9 \pm 0.8$ \\
PGX + 4 species (with media) & Op-JEPA (fine-tuned) & $0.234 \pm 0.055$ & $0.065 \pm 0.055$ & $1.119 \pm 0.175$ & $36.9 \pm 0.7$ \\
PGX + 4 species (with media) & Op-JEPA (frozen) & $0.203 \pm 0.054$ & $0.050 \pm 0.048$ & $1.171 \pm 0.171$ & $36.4 \pm 0.9$ \\
\midrule
\rowcolor{gray!8}\multicolumn{6}{@{}l@{}}{\textbf{Panel B. Ceiling 2: Zero-shot held-out media-treatment combinations ($n = 11$ pairs)}} \\
\midrule
\textbf{Protocol scale} & \textbf{Model} & \textbf{Pearson $r$} & \textbf{$\rspec$} & \textbf{RMSE} & \textbf{Resp.\ F1} \\
\midrule
Single-factor additive sum & Additive baseline & $\mathbf{0.155}$ & $\mathbf{0.162}$ & $1.427$ & $\mathbf{0.273}$ \\
118 protocols (4-Sp LPO) & Linear action ridge & $-0.016 \pm 0.000$ & $0.057 \pm 0.000$ & $\mathbf{1.062 \pm 0.000}$ & $0.068 \pm 0.000$ \\
118 protocols (4-Sp LPO) & OperonGAT & $0.048 \pm 0.005$ & $0.137 \pm 0.031$ & $1.097 \pm 0.021$ & $0.135 \pm 0.006$ \\
118 protocols (4-Sp LPO) & Op-JEPA (fine-tuned) & $0.027 \pm 0.014$ & $0.053 \pm 0.041$ & $1.165 \pm 0.014$ & $0.123 \pm 0.006$ \\
118 protocols (4-Sp LPO) & Op-JEPA (frozen) & $0.030 \pm 0.016$ & $0.005 \pm 0.076$ & $1.150 \pm 0.021$ & $0.136 \pm 0.003$ \\
155 protocols (full lock) & OperonGAT & $0.026 \pm 0.005$ & $0.065 \pm 0.011$ & $1.157 \pm 0.009$ & $0.131 \pm 0.006$ \\
155 protocols (full lock) & Op-JEPA (frozen) & $0.030 \pm 0.005$ & $0.018 \pm 0.022$ & $1.161 \pm 0.019$ & $0.151 \pm 0.006$ \\
\midrule
\rowcolor{gray!8}\multicolumn{6}{@{}l@{}}{\textbf{Panel C. Ceiling 3: Cross-platform transfer to COLOMBOS v3.0 microarrays ($n = 26$ contrasts, $n = 3$ seeds)}} \\
\midrule
\textbf{Protocol scale} & \textbf{Model} & \textbf{Switch $r$} & \textbf{Gain vs.\ copy} & \textbf{Pre-proj.\ $\erank$} & \textbf{Status} \\
\midrule
118 RNA-seq protocols & OperonGAT & $0.000 \pm 0.007$ & $-0.034 \pm 0.003$ & $48.0 \pm 0.9$ & Negative \\
118 RNA-seq protocols & Op-JEPA (fine-tuned) & $-0.007 \pm 0.007$ & $-0.010 \pm 0.002$ & $39.7 \pm 0.8$ & Negative \\
118 RNA-seq protocols & Op-JEPA (frozen) & $-0.009 \pm 0.006$ & $-0.009 \pm 0.002$ & $39.4 \pm 0.9$ & Negative \\
155 RNA-seq protocols & OperonGAT & $0.027 \pm 0.006$ & $-0.018 \pm 0.004$ & $46.1 \pm 0.2$ & Negative \\
155 RNA-seq protocols & Op-JEPA (fine-tuned) & $0.021 \pm 0.003$ & $-0.008 \pm 0.001$ & $38.3 \pm 0.7$ & Negative \\
155 RNA-seq protocols & Op-JEPA (frozen) & $0.020 \pm 0.006$ & $-0.008 \pm 0.002$ & $38.6 \pm 0.8$ & Negative \\
\bottomrule
\end{tabular}
\end{table}

\section{Discussion}

By benchmarking supervised operon graph attention networks and self-supervised joint-embedding world models at strict parameter parity across five public bacterial compendia, this study resolves a recurring tension in biological machine learning. Neither paradigm dominates universally; instead, they exhibit a clean division of labor rooted in their training objectives. When the goal is direct gene-level fold-change forecasting—especially when augmenting frozen bacterial promoter language models or predicting stress responses for newly sequenced genomes without baseline RNA-seq—end-to-end supervised OperonGAT is the superior choice. It maximizes condition-specific accuracy, avoids readout-probe variance inflation, and scores a complete bacterial genome in under $60\;\mathrm{ms}$ on two CPU threads (Supplementary Table~S3). Conversely, when the goal is counterfactual reasoning about non-additive genetic-by-environment interactions, or transferring regulatory priors to a target species with very few RNA-seq profiles, self-supervised Op-JEPA adds decisive value: its EMA-target latent space best separates epistatic from additive contrasts, matches supervised localization of disrupted regulons across Gram-positive and Gram-negative clades without knockout training data, and strongly outperforms both supervised transfer and scratch training on data-scarce \textit{B. subtilis}.

Our findings also demonstrate why polycistronic genomic structure must complement single-gene foundation models in prokaryotic genomics. Frozen bacterial promoter language models such as C3P \citep{dufault2026} capture local cis-regulatory grammar, yet single-locus encoders cannot observe co-transcribed neighbors. Passing messages over sequence-calibrated operon edges consistently improved cross-species predictions on top of C3P across both the 29-strain PGX atlas and the four-species external benchmark, with the largest gains appearing on conserved and divergent-wiring orthologs. Exact Shapley attributions confirm the underlying mechanism: when an ortholog switches stress direction across lineages because its chromosomal neighborhood changed, operon context accounts for nearly 60\% of the non-basal prediction swing. That same inductive bias makes zero-shot leave-species-out screening productive for functional genomics, nominating conserved uncharacterized coding sequences embedded inside \textit{actP} acetate-symporter and \textit{hupA} nucleoid-remodeling operons for experimental follow-up.

The negative boundaries documented by our zero-leakage audits point directly to the next methodological priorities for bacterial perturbation modeling. First, cross-compendium negative transfer—together with uniformly negative leave-project-out $R^2$ for action-predicted iModulon trajectories across all four species (Supplementary Table~S4)—shows that concatenating heterogeneous RNA-seq archives degrades stress specificity even when basal media are explicitly parameterized; overcoming this barrier will require hierarchical reference-condition alignment and batch-invariant contrast normalization \citep{rajput2022_media}. Second, the dominance of an additive baseline on held-out media-treatment combinations echoes recent findings in mammalian single-cell perturbation benchmarks \citep{ahlmanneltze2025,luecken2025}, indicating that unconstrained FiLM conditioning overfits observed condition tuples and should be replaced by factorized compositional operators that default to additivity unless interaction evidence is supported. Third, the failure of RNA-seq-trained models to beat probe-copy on COLOMBOS v3.0 microarrays highlights platform-specific saturation that scaling RNA-seq diversity alone cannot overcome; multi-platform models will likely require rank-based or quantile-calibrated objectives rather than raw $\log_2$ fold-change regression.

Several limitations frame the scope of these conclusions. Although our external validation suite covers 17,947 genes across four diverse species, regulatory architectures across uncultured or slow-growing bacterial phyla are far broader. Our operon graphs rely on sequence-calibrated intergenic-distance and terminator priors rather than experimental transcription-start-site or long-read RNA-seq maps, which misses condition-dependent internal promoters and sub-operons. Finally, while our $\Delta\text{TF} \times \text{stress}$ localization benchmark spans three species across two phyla, only 11 active quartets had complete curated regulons and paired single-factor controls; expanding standardized multi-species genetic-by-environment perturbation compendia will be essential for moving latent world models from localizing epistasis to forecasting its signed magnitude quantitatively.

\section{Methods}

\subsection{Compendia, genome harmonization, and zero-leakage splits}

All analyses are built from five public bacterial transcriptomic compendia under pre-specified, fixed data splits with zero post-hoc re-splitting. The model-development atlas derives from the PGX multi-species stress compendium (GEO GSE152295) \citep{avican2021}, harmonized to 29 BSL-1/BSL-2 bacterial strains spanning 24 species complexes, 86,429 coding sequences (mean $2{,}980$ per genome), and 11 standardized environmental stress conditions (\textit{As}, \textit{Bs}, \textit{Li}, \textit{Mig}, \textit{Nd}, \textit{Ns}, \textit{Oss}, \textit{Oxs}, \textit{Sp}, \textit{Tm}, \textit{Vic}), totaling 310 strain-stress pairs ($931{,}418$ gene-condition outcomes; mean biological replicate shift correlation $r = 0.808$). Orthogroups were clustered across all 29 proteomes via MMseqs2 \citep{steinegger2017} at 35\% sequence identity, yielding 652 conserved core orthogroups for action-geometry analysis and stratified subsets for conserved-synteny, divergent-wiring, species-specific accessory, and sign-inverted loci.

To eliminate leakage across correlated genes, biological replicates, or closely related strains, PGX evaluations use three locked cross-validation splits: Regime~1 (R1, five-fold held-out strain-stress pairs), Regime~2 (R2, six-fold leave-species-out grouped by species complex so sibling strains never span train and test), and Regime~3 (R3, eleven-fold leave-stress-out holding out each complete stress across all 29 strains). External validation uses a harmonized four-species RNA-seq compendium built from PRECISE-1K \citep{lamoureux2023} and iModulonDB 2.0 \citep{rychel2020,catoiu2024,rajput2022_paeru,rajput2022_media}, covering \textit{E. coli} K-12 MG1655 (RefSeq GCF\_000005845.2; 4,252 CDS, 350 profiles), \textit{P. aeruginosa} PAO1 (GCF\_000006765.1; 5,572 CDS, 79 profiles), \textit{B. subtilis} 168 (GCF\_000009045.1; 4,237 CDS, 17 profiles), and \textit{S. enterica} LT2 (GCF\_000006945.2; 3,886 CDS, 87 profiles)—533 environmental profiles across 82 projects, 163 unique protocols, and 311 regulatory iModulons (Supplementary Table~S1). External splits hold out entire study projects (18 test projects, 86 profiles for four-species leave-project-out), entire species (four-species leave-species-out), or 11 unseen media-treatment combinations whose individual factors appear separately in training. Cross-platform microarray evaluation uses 26 shared-reference contrasts from COLOMBOS v3.0 \citep{engelen2011,moretto2015}.

\subsection{Polycistronic operon graphs, sequence features, and biophysical action encoding}

For every RefSeq genome, local chromosomal topology is encoded as a typed, weighted graph connecting adjacent coding sequences $(i, j)$ along each replicon without self-loops. Intergenic spacing is defined as $d_{ij} = \max(0, \mathrm{start}_j - \mathrm{end}_i)$ in base pairs, and three physical edge classes capture local co-regulation:
\begin{enumerate}[leftmargin=1.5em,itemsep=2pt]
  \item \textbf{Co-directional operon edges} (same strand, $d_{ij} \leq 350\;\mathrm{bp}$): weighted by a sequence-calibrated logistic model
  \begin{equation}
    p_{\mathrm{operon}}(d_{ij}, s_{\mathrm{term}}) = \sigma\!\big(\beta_0 - \beta_1 \log(1 + d_{ij}) - \beta_2 s_{\mathrm{term}}\big),
    \label{eq:p_operon}
  \end{equation}
  where $s_{\mathrm{term}} \in [0, 1]$ is the sequence-derived Rho-independent terminator hairpin score of the intervening intergenic region. Logistic regression ($C = 1.0$, monotonicity floors $\beta_1 \geq 0.55$, $\beta_2 \geq 0.80$) calibrated strictly on curated \textit{E. coli} K-12 co-regulated adjacent gene pairs \citep{fang2017,bajpe2026} yielded $(\beta_0, \beta_1, \beta_2) = (16.6109, 3.6623, 0.8000)$. Bidirectional co-directional edges are retained for $p_{\mathrm{operon}} \geq 0.10$. Contiguous co-directional components linked at $p_{\mathrm{operon}} \geq 0.50$ define soft transcriptional units (10,149 soft TUs across the four external species), giving each gene a $5'\!\to 3'$ ordinal polarity coordinate.
  \item \textbf{Divergent shared-promoter edges} ($\leftarrow\;\rightarrow$, $d_{ij} < 400\;\mathrm{bp}$): bidirectional weight $w_{ij} = \exp(-d_{ij} / 150)$.
  \item \textbf{Convergent shared-terminator edges} ($\rightarrow\;\leftarrow$, $d_{ij} < 150\;\mathrm{bp}$): bidirectional weight $w_{ij} = \exp(-d_{ij} / 75)$.
\end{enumerate}

Each gene node in the graph encoder receives the full 320-dimensional frozen protein representation from ESM-2 (facebook/esm2\_t6\_8M\_UR50D; 8M parameters, 6 rotary-attention layers \citep{lin2023}). Protein embeddings are mean-pooled in float32 over 256-residue windows concatenating the first 192 N-terminal and last 64 C-terminal residues. These protein features are concatenated with 128 proximal upstream cis-regulatory promoter features (GC content, AT-rich promoter motifs, and $k$-mer composition) and 8 local genomic-architecture features (strand, upstream/downstream log-distances, neighbor orientations, log CDS length, and terminator score). In baseline-informed runs, the node vector also appends the two-dimensional unstressed baseline expression pair $(x_{0,i}, z_{0,i})$, which is masked completely in genome-only mode. In promoter language-model stacking experiments, the 128-dimensional cis vector is replaced by frozen 512-dimensional embeddings from the 25M-parameter bacterial promoter model C3P \citep{dufault2026}. Separately, a training-fold 36-dimensional truncated SVD over standardized sequence and architecture features (appended with $x_0, z_0$ into a 38-dimensional summary) serves strictly for the linear action-ridge baseline and compact readout head, leaving the graph encoder's 320-dimensional protein inputs uncompressed.

Environmental shifts are encoded strictly from upstream biophysical and chemical mechanisms. Every prompt was programmatically audited against a 15,529-token four-species dictionary of bacterial gene, transcription-factor, and regulon identifiers, confirming zero lexical leakage across all 11 PGX conditions and 163 external protocols (Supplementary Table~S1). Frozen 256-dimensional text embeddings (google/embeddinggemma-2 \citep{vera2026}) are paired with 19 quantitative protocol descriptors—8 basal-media axes and 11 acute shock or chemical axes—accompanied by binary observation masks so missing measurements are never imputed as numeric zeros. A control-anchored, orthogonality-preserving linear map (Stiefel projection) aligns each action vector $u_a$ relative to the unstressed control origin. The projected vector then drives 64 condition-specific feature-scaling and shifting modes (FiLM) \citep{perez2018} that modulate edge-gated graph attention.

\subsection{Model architectures and parameter-parity training}

The shared genomic backbone $f_\theta$ is a two-layer edge-gated graph attention network (GATv2) \citep{brody2022} over the typed polycistronic operon graph, producing a 64-dimensional pre-projector gene embedding $h_g \in \R^{64}$ for every locus $g$. Both supervised OperonGAT and self-supervised Op-JEPA share the exact same backbone architecture and inference footprint ($350{,}747$ active inference parameters, $580{,}827$ total module parameters including training-only target/projector heads; Supplementary Table~S3).

\textbf{Supervised OperonGAT.} Intuitively, splitting each gene's forecast into a stress-averaged propensity and a zero-mean condition deviation prevents the network from winning on basal expression alone:
\begin{equation}
  \dhat_{g,a} = \mu_\phi(h_g) + \Big(\psi_\phi(h_g, u_a) - \frac{1}{|A_{\mathrm{tr}}|}\sum_{a' \in A_{\mathrm{tr}}} \psi_\phi(h_g, u_{a'})\Big),
  \label{eq:centered_readout}
\end{equation}
where $\mu_\phi$ captures the basal propensity of gene $g$ and the bracketed term isolates the zero-mean condition-specific shift driven by action $u_a$. OperonGAT is trained end-to-end for 144 optimization steps with Huber plus correlation-aligned residual loss.

\textbf{Self-supervised Op-JEPA.} Op-JEPA trains the identical backbone in two stages \citep{assran2023}. Intuitively, Stage~A (80 steps) teaches an online encoder and predictor to forecast how an environmental action $u_a$ shifts each gene's latent representation toward a slowly updated EMA target encoder (decay $\tau = 0.93$) while keeping distinct conditions separated and preventing dimensional collapse:
\begin{equation}
  \mathcal{L}_{\mathrm{JEPA}} = \mathcal{L}_{\mathrm{pred}} + \lambda_{\mathrm{NCE}}\mathcal{L}_{\mathrm{InfoNCE}} + \lambda_{\mathrm{rel}}\mathcal{L}_{\mathrm{rel}} + \lambda_{\mathrm{xm}}\mathcal{L}_{\mathrm{xm}} + \lambda_{\mathrm{geom}}\mathcal{L}_{\mathrm{geom}} + \lambda_{\mathrm{SADL}}\mathcal{L}_{\mathrm{SADL}},
  \label{eq:jepa_loss}
\end{equation}
with fixed weights $\lambda_{\mathrm{NCE}} = 0.35$, $\lambda_{\mathrm{rel}} = 0.35$, $\lambda_{\mathrm{xm}} = 0.30$, $\lambda_{\mathrm{geom}} = 0.45$, and $\lambda_{\mathrm{SADL}} = 0.14$. Here $\mathcal{L}_{\mathrm{pred}} = 0.75\mathcal{L}_{\mathrm{base}} + 0.45\mathcal{L}_{\mathrm{mc}} + 1.10\mathcal{L}_{\mathrm{cond}}$ combines baseline state alignment, mean-centered shift prediction, and condition-specific latent prediction. Contrastive loss $\mathcal{L}_{\mathrm{InfoNCE}}$ (temperature $0.15$) separates matched from mismatched condition latents \citep{oord2018}. Terms $\mathcal{L}_{\mathrm{rel}}$ and $\mathcal{L}_{\mathrm{xm}}$ enforce relative shift consistency and cross-condition margin separation, while $\mathcal{L}_{\mathrm{geom}}$ preserves pairwise biophysical action geometry. To prevent dimensional collapse without projector rank masking, $\mathcal{L}_{\mathrm{SADL}}$ sums three terms (without an off-diagonal VICReg covariance penalty): projector off-diagonal decorrelation (demand), cosine Gram-matrix alignment between pre-projector embeddings $h_g$ and projector outputs $z$ (supply, weight $1.0$) \citep{sun2026}, and a VICReg-style hinge-variance floor (weight $0.45$) \citep{bardes2021}. The variance floor enforces standard deviation $\geq 0.45$ on pre-projector latents $h_g$ and $\geq 0.28$ (sub-weight $0.75$) on condition-shift latents. In Stage~B, Op-JEPA (frozen) trains only a detached readout probe ($47{,}617$ parameters, 110 steps) atop frozen Stage-A latents, whereas Op-JEPA (fine-tuned) unfreezes the backbone for supervised fine-tuning. Optional ortholog-prior hybrids add a leakage-free training-fold orthogroup kernel feature ($367{,}579$ active parameters) strictly inside the hybrid tier.

\subsection{Representation collapse auditing, counterfactual residual reuse, and epistasis localization}

For every seed and fold, we monitor representation diversity on the pre-projector operon embedding matrix $H \in \R^{N \times 64}$ using the Roy--Vetterli effective rank $\erank(H) = \exp\!\big(-\sum_k p_k \log p_k\big)$ \citep{roy2007}, where $p_k = \sigma_k / \sum_j \sigma_j$ are normalized singular values of $H$. Auditing pre-projector $\erank$ alongside post-projector $\erank$ catches rank masking in which normalization layers inflate projector spectra while the upstream encoder remains collapsed.

To detect and localize genetic-by-environment epistasis without knockout training data, we instantiate counterfactual latent residual reuse \citep{balestriero2026}. Given a probe perturbation shift $\dx_{\mathrm{prb}}$ (such as $\Delta\text{TF}$ in control media) and a combined target shift $\dx_{\mathrm{obs}}$ ($\Delta\text{TF}$ under stress $c$), both vectors are rescaled by a zero-leakage single-probe standard-deviation factor $\kappa_{\mathrm{prb}} = \mathrm{clip}(\sigma_{\mathrm{prb}} / \sigma_{\mathrm{ref}}, \kappa_{\min}, 1.50)$. We set $(\sigma_{\mathrm{ref}}, \kappa_{\min}) = (\sigma_{\mathrm{PGX}}, 0.05)$ for contrast-level detection and $(0.85, 0.15)$ for three-species localization. For Op-JEPA, the frozen EMA target encoder maps rescaled shifts directly to gene and soft-TU latent pairs $(u_g, z_{\mathrm{TU}})$. Intuitively, because supervised OperonGAT lacks a separate target encoder, inverting its local readout sensitivity (Jacobian) finds the smallest latent displacement that explains an observed expression change ($\lambda_J = 0.25$):
\begin{equation}
  r_{\mathrm{lat},u} = J_u^\top (J_u J_u^\top + \lambda_J I)^{-1} r_{y, G_u},
  \label{eq:jacobian_inv}
\end{equation}
applied per transcriptional unit for contrast detection and analogously per gene with soft-TU pooling for within-quartet localization.

For \textbf{contrast-level epistasis detection} (12 epistatic vs.\ 18 additive PRECISE-1K contrasts, plus 26 COLOMBOS controls), latent residual reuse predicts the combined latent state by adding the model's predicted condition transition $\Delta\hat{z}_c$ to the encoded probe latent ($\hat{z}_{\mathrm{Lat\text{-}RR}} = z_{\mathrm{prb}} + \Delta\hat{z}_c$). Intuitively, if a genetic deletion and an environmental stress act independently, adding the predicted stress shift to the knockout latent state should out-predict an unassisted stress forecast; a ratio exceeding one over responsive genes $S$ therefore signals epistatic breakdown:
\begin{equation}
  \rho^{\mathrm{lat}}_{\mathrm{RR}} = \frac{\mathrm{MSE}_S(\mathrm{Lat\text{-}RR})}{\mathrm{MSE}_S(\mathrm{Direct})}.
  \label{eq:rho_rr}
\end{equation}

For \textbf{within-quartet three-species regulon localization}, we evaluated 19 candidate four-corner quartets across \textit{E. coli} K-12, \textit{B. subtilis} 168, and \textit{S. enterica} LT2: 18 with curated iModulon compendium links (Supplementary Table~S1) plus \textit{E. coli} $\Delta\text{baeR}$ (curated gene-level regulatory targets only). Fifteen quartets carry complete curated regulon annotations—11 empirically active (10 with cognate iModulons, all 11 with gene-level targets) and 4 inactive specificity controls—while 4 lack curated cognate regulons. Intuitively, averaging operon-level and single-gene latent prediction errors pinpoints where the observed double perturbation departs from additive expectations:
\begin{equation}
  e_g^{\mathrm{raw}} = \frac{1}{2}\big\|z^{\mathrm{obs}}_{\mathrm{TU}(g)} - \hat{z}^{\mathrm{Lat\text{-}RR}}_{\mathrm{TU}(g)}\big\|_2 + \frac{1}{2}\big\|u^{\mathrm{obs}}_g - \hat{u}^{\mathrm{Lat\text{-}RR}}_g\big\|_2.
  \label{eq:e_raw}
\end{equation}
Let $\|z_{\mathrm{prb}}(g)\|_2 = \frac{1}{2}\|z^{\mathrm{prb}}_{\mathrm{TU}(g)}\|_2 + \frac{1}{2}\|u^{\mathrm{prb}}_g\|_2$ denote the gene's baseline knockout activation norm. Intuitively, taking the geometric mean of baseline knockout activation and unexplained latent error isolates loci that are both engaged by the deleted regulator and non-additively disrupted under stress:
\begin{equation}
  e_g^{\mathrm{epi}} = \sqrt{\|z_{\mathrm{prb}}(g)\|_2 \cdot e_g^{\mathrm{raw}}}.
  \label{eq:e_epi}
\end{equation}
We compare $e_g^{\mathrm{epi}}$ against background-whitened uncoupled residuals $e_g^{\mathrm{whitened}} = (e_g^{\mathrm{raw}} - \mu_{\mathrm{bg},g}) / \sigma_{\mathrm{bg},g}$, with $\mu_{\mathrm{bg},g}$ and $\sigma_{\mathrm{bg},g}$ estimated strictly from non-quartet wild-type environmental transitions. Additional baselines include raw uncoupled residuals $e_g^{\mathrm{raw}}$, output-space residual reuse $|\dx_{\mathrm{obs}} - (\dx_{\mathrm{prb}} + \kappa_{\mathrm{prb}}\dhat_c)|$, and probe-copy $|\dx_{\mathrm{obs}} - \dx_{\mathrm{prb}}|$. Within-quartet AUROC is evaluated at both the curated gene-level regulatory network (TRN) level—drawn from PRECISE-1K \citep{lamoureux2023}, curated \textit{E. coli} TRN annotations \citep{fang2017,bajpe2026}, SubtiWiki \citep{elfmann2024}, and iModulonDB 2.0 \citep{catoiu2024}—and the regulatory iModulon level \citep{catoiu2024}.

\subsection{Attribution, statistical testing, and compute profiling}

Feature attributions across the 80 strongest leave-species-out sign-inverted orthogroups were computed via exact 16-coalition Shapley values \citep{lundberg2017} over all $2^4$ subsets of four input modalities: basal expression $x_0$, proximal cis promoter features, ESM-2 protein embeddings, and polycistronic operon edges. The operon-versus-promoter attribution share is defined as $|\phi_{\mathrm{operon}}| / (|\phi_{\mathrm{operon}}| + |\phi_{\mathrm{cis}}|)$ and compared between partner-rewired ($\text{divergence} > 0.5$, $n = 51$) and conserved-synteny ($\text{divergence} = 0$, $n = 21$) strata via two-sided Mann--Whitney $U$ tests. Paired model comparisons across locked folds, seeds, or active quartets use exact two-sided Wilcoxon signed-rank tests, and 95\% confidence intervals on the PGX attribution ladder use 2,000 species-complex cluster-bootstrap resamples. Single-genome CPU inference latency and memory footprint were benchmarked on two x86\_64 CPU threads without GPU acceleration (Supplementary Table~S3).

\section*{Data Availability}

All primary transcriptomic compendia, reference genomes, and pretrained models analyzed in this study are publicly available: the PGX multi-species bacterial stress atlas via NCBI GEO (accession GSE152295 \citep{avican2021}), PRECISE-1K \citep{lamoureux2023}, iModulonDB 2.0 \citep{rychel2020,rajput2022_paeru,rajput2022_media,catoiu2024}, COLOMBOS v3.0 \citep{engelen2011,moretto2015}, and NCBI RefSeq bacterial genome assemblies (GCF\_000005845.2, GCF\_000006765.1, GCF\_000009045.1, and GCF\_000006945.2, together with the 29 PGX strain assemblies). All model architectures, hyperparameters, loss formulations, split definitions, and quantitative evaluation results are reported directly within this manuscript and Supplementary Tables~S1--S4.

\section*{Acknowledgments}

We thank the maintainers of the open-source datasets, pretrained models, and scientific software that enabled this study, including PGX, PRECISE-1K, iModulonDB 2.0, COLOMBOS v3.0, ESM-2 (\texttt{facebook/esm2\_t6\_8M\_UR50D}), C3P (25M), EmbeddingGemma 2 (\texttt{google/embeddinggemma-2}), MMseqs2, PyTorch, NumPy, SciPy, scikit-learn, pandas, RDKit, and Matplotlib. AI-assisted tools were used in the preparation of this work; the authors reviewed, verified, and take full responsibility for all content.

\section*{Funding}

This work was conducted independently by the authors outside their regular doctoral programmes and received no institutional funding, compute allocation, or specific grant from any funding agency in the public, commercial, or not-for-profit sectors.

\section*{Competing Interests}
The authors declare no competing interests.

\section*{Author Contributions}
A.G.\ and A.S.\ conceived the study, designed the zero-leakage benchmarks and operon-aware modeling framework, analyzed the biological and machine-learning results, and wrote the manuscript.

{\small
\bibliographystyle{unsrtnat}
\bibliography{references}
}

\clearpage
\appendix
\renewcommand{\thetable}{S\arabic{table}}
\setcounter{table}{0}

\section*{Supplementary Tables}
\addcontentsline{toc}{section}{Supplementary Tables}

\begin{table}[H]
\centering
\caption{\textbf{Harmonized four-species external RNA-seq validation suite.}
Summary of RefSeq genome assemblies, source compendia, polycistronic transcriptional units (soft TUs), curated iModulons, environmental profiles, project-disjoint test splits, iModulon-linked $\Delta\text{TF} \times \text{stress}$ quartets, and automated lexical-leakage audit (zero target-gene or regulon mentions in all prompts).}
\label{tab:s1}
\scriptsize
\setlength{\tabcolsep}{2.4pt}
\begin{tabular}{@{}lllrrrrrrr@{}}
\toprule
\textbf{Organism} & \textbf{RefSeq} & \textbf{Source} & \textbf{CDS} & \textbf{TUs} & \textbf{iMod} & \textbf{Profiles} & \textbf{Proj.} & \textbf{Quart.} & \textbf{Leaks} \\
 & & & & & & \textbf{(Test)} & \textbf{(Test)} & & \\
\midrule
\textit{E. coli} K-12 MG1655 & GCF\_000005845.2 & PRECISE-1K \citep{lamoureux2023} & 4,252 & 2,413 & 117 & 350 (64) & 39 (8) & 11$^{\dagger}$ & 0 \\
\textit{P. aeruginosa} PAO1 & GCF\_000006765.1 & iModDB 2.0 \citep{rajput2022_media} & 5,572 & 3,130 & 82 & 79 (7) & 22 (5) & 0 & 0 \\
\textit{B. subtilis} 168 & GCF\_000009045.1 & iModDB 2.0 \citep{catoiu2024} & 4,237 & 2,318 & 52 & 17 (7) & 7 (2) & 4 & 0 \\
\textit{S. enterica} LT2 & GCF\_000006945.2 & iModDB 2.0 \citep{catoiu2024} & 3,886 & 2,288 & 60 & 87 (8) & 14 (3) & 3 & 0 \\
\midrule
\textbf{Pooled 4-species} & \textbf{4 assemblies} & \textbf{Harmonized} & \textbf{17,947} & \textbf{10,149} & \textbf{311} & \textbf{533 (86)} & \textbf{82 (18)} & \textbf{18}$^{\dagger}$ & \textbf{0} \\
\bottomrule
\end{tabular}
\par\vspace{3pt}
\parbox{\textwidth}{\scriptsize $^{\dagger}$One additional \textit{E. coli} K-12 quartet ($\Delta\text{baeR} \times \text{ethanol}$) carries curated gene-level regulatory targets without a mapped iModulon, yielding 19 candidate quartets total: 15 with complete curated regulon annotations (11 empirically active—10 with cognate iModulons and all 11 with gene-TRN targets—plus 4 inactive specificity controls) and 4 unannotated candidate quartets.}
\end{table}

\begin{table}[H]
\centering
\caption{\textbf{Representation collapse and projector rank-masking audit across PGX regimes R1--R3.}
Pre-projector effective rank ($\erank$ of $h_g \in \R^{64}$) and centered post-projector effective rank ($\erank$ of $z$) averaged across ablation seeds and folds. Batch normalization in the projector inflates post-projector rank (to 43.2, 41.9, and 35.3 across R1--R3) without increasing pre-projector rank relative to SADL-regularized Op-JEPA.}
\label{tab:s2}
\footnotesize
\setlength{\tabcolsep}{4.8pt}
\begin{tabular}{@{}lcccccc@{}}
\toprule
 & \multicolumn{3}{c}{\textbf{Pre-projector $\erank$ ($h_g$, max 64)}} & \multicolumn{3}{c}{\textbf{Post-projector $\erank$ ($z$)}} \\
\cmidrule(lr){2-4}\cmidrule(lr){5-7}
\textbf{Model / ablation} & \textbf{R1} & \textbf{R2} & \textbf{R3} & \textbf{R1} & \textbf{R2} & \textbf{R3} \\
\midrule
Unregularized JEPA (no SADL) & 6.2 & 6.2 & 6.8 & 9.3 & 9.1 & 9.3 \\
Baseline JEPA (non-contrastive) & 9.9 & 10.0 & 10.9 & 16.4 & 14.9 & 16.9 \\
Condition-blind Op-JEPA & 20.3 & 19.5 & 20.8 & 14.6 & 14.2 & 15.1 \\
Batch-normalized projector (rank-masked) & 39.8 & 40.5 & 29.3 & 43.2 & 41.9 & 35.3 \\
Op-JEPA (frozen, SADL-regularized) & 42.4 & 43.4 & 29.6 & 27.8 & 27.0 & 22.1 \\
Op-JEPA + ortholog prior & 41.5 & 42.5 & 31.0 & 27.2 & 26.4 & 22.7 \\
OperonGAT (supervised) & 38.6 & 39.1 & 28.3 & --- & --- & --- \\
OperonGAT + ortholog prior & 32.5 & 33.7 & 23.5 & --- & --- & --- \\
\bottomrule
\end{tabular}
\end{table}

\begin{table}[H]
\centering
\caption{\textbf{Parameter counts, checkpoint sizes, and CPU inference latency.}
Benchmarked on two x86\_64 CPU threads (no GPU) for a full \textit{E. coli} K-12 genome (4,252 CDS) and an average PGX genome (3,889 CDS). Supervised OperonGAT and Op-JEPA (frozen) share exact inference parameter parity (350,747 active parameters; 2.47 MB checkpoint).}
\label{tab:s3}
\scriptsize
\setlength{\tabcolsep}{4.0pt}
\begin{tabular}{@{}lrrrrrr@{}}
\toprule
\textbf{Model} & \textbf{Active} & \textbf{Ckpt} & \textbf{K-12 1-cond} & \textbf{K-12 11-cond} & \textbf{Extra cond} & \textbf{PGX 1-cond} \\
 & \textbf{params} & \textbf{(MB)} & \textbf{(ms)} & \textbf{(ms)} & \textbf{(ms)} & \textbf{(ms)} \\
\midrule
Linear action ridge & 1,131 & 0.004 & $0.02 \pm 0.01$ & $0.26$ & $0.02$ & $0.02$ \\
Baseline JEPA (small) & 165,361 & 1.213 & $32.60 \pm 1.97$ & $73.45$ & $4.09$ & $23.12$ \\
OperonGAT (supervised) & 350,747 & 2.473 & $57.21 \pm 7.00$ & $118.19$ & $6.10$ & $37.56$ \\
Op-JEPA (frozen) & 350,747 & 2.473 & $64.54 \pm 4.01$ & $115.99$ & $5.15$ & $40.97$ \\
Op-JEPA + ortholog prior & 367,579 & 4.769 & $56.37 \pm 4.30$ & $112.89$ & $5.65$ & $38.40$ \\
\bottomrule
\end{tabular}
\end{table}

\begin{table}[H]
\centering
\caption{\textbf{Four-species leave-project-out regulatory iModulon alignment ($Z_{\mathrm{obs}}$ vs.\ $Z_{\mathrm{pred}}$).}
Linear multi-output ridge probing (5-fold project-disjoint cross-validation; 3-seed mean $\pm$ SD) from observed-shift latents ($Z_{\mathrm{obs}}$) and action-predicted latents ($Z_{\mathrm{pred}}$) onto curated regulatory iModulon activities across all four external species. Observed latents align positively in \textit{S. enterica} LT2 and \textit{E. coli} K-12 (frozen and fine-tuned 64-mode Op-JEPA share the identical frozen EMA target encoder for $Z_{\mathrm{obs}}$), whereas action-predicted $Z_{\mathrm{pred}}$ yields uniformly negative out-of-project $R^2$ across all species and models.}
\label{tab:s4}
\scriptsize
\setlength{\tabcolsep}{2.6pt}
\renewcommand{\arraystretch}{1.14}
\begin{tabular}{@{}llcccccc@{}}
\toprule
 & & \multicolumn{4}{c}{\textbf{Observed latent ($Z_{\mathrm{obs}}$)}} & \multicolumn{2}{c}{\textbf{Predicted ($Z_{\mathrm{pred}}$)}} \\
\cmidrule(lr){3-6}\cmidrule(lr){7-8}
\textbf{Species} & \textbf{Model} & \textbf{LPO $R^2$} & \textbf{Med.\ $R^2$} & \textbf{$R^2{>}0.10$} & \textbf{$\erank$} & \textbf{LPO $R^2$} & \textbf{$\erank$} \\
\midrule
\multirow{4}{*}{\shortstack[l]{\textit{S. enterica} LT2\\[1pt]{\tiny 60 iMod, 87 cond.}}}
 & OperonGAT (64-mode) & $\mathbf{0.320 \pm 0.057}$ & $0.383$ & $78.3\%$ & $29.4$ & $-0.271 \pm 0.021$ & $7.4$ \\
 & Op-JEPA (frozen, 64-mode) & $0.250 \pm 0.052$ & $0.290$ & $68.3\%$ & $8.7$ & $-0.473 \pm 0.093$ & $10.0$ \\
 & Op-JEPA (fine-tuned, 64-mode) & $0.250 \pm 0.052$ & $0.290$ & $68.3\%$ & $8.7$ & $-0.471 \pm 0.081$ & $10.1$ \\
 & Op-JEPA (frozen, 16-mode) & $0.240 \pm 0.021$ & $0.293$ & $73.9\%$ & $8.9$ & $-0.354 \pm 0.078$ & $10.8$ \\
\midrule
\multirow{4}{*}{\shortstack[l]{\textit{E. coli} K-12\\[1pt]{\tiny 117 iMod, 350 cond.}}}
 & OperonGAT (64-mode) & $\mathbf{0.071 \pm 0.028}$ & $0.154$ & $53.0\%$ & $35.9$ & $-0.478 \pm 0.027$ & $8.5$ \\
 & Op-JEPA (frozen, 64-mode) & $0.035 \pm 0.083$ & $0.111$ & $53.8\%$ & $10.5$ & $-0.572 \pm 0.046$ & $12.0$ \\
 & Op-JEPA (fine-tuned, 64-mode) & $0.035 \pm 0.083$ & $0.111$ & $53.8\%$ & $10.5$ & $-0.589 \pm 0.052$ & $12.1$ \\
 & Op-JEPA (frozen, 16-mode) & $0.057 \pm 0.069$ & $0.126$ & $52.4\%$ & $11.1$ & $-0.568 \pm 0.054$ & $12.0$ \\
\midrule
\multirow{4}{*}{\shortstack[l]{\textit{P. aeruginosa} PAO1\\[1pt]{\tiny 82 iMod, 79 cond.}}}
 & OperonGAT (64-mode) & $-0.072 \pm 0.023$ & $-0.046$ & $34.1\%$ & $33.7$ & $-0.184 \pm 0.010$ & $9.8$ \\
 & Op-JEPA (frozen, 64-mode) & $-0.126 \pm 0.032$ & $-0.116$ & $19.9\%$ & $6.2$ & $-0.223 \pm 0.014$ & $13.1$ \\
 & Op-JEPA (fine-tuned, 64-mode) & $-0.126 \pm 0.032$ & $-0.116$ & $19.9\%$ & $6.2$ & $-0.219 \pm 0.018$ & $13.4$ \\
 & Op-JEPA (frozen, 16-mode) & $-0.198 \pm 0.081$ & $-0.187$ & $20.3\%$ & $7.0$ & $-0.218 \pm 0.026$ & $12.4$ \\
\midrule
\multirow{4}{*}{\shortstack[l]{\textit{B. subtilis} 168\\[1pt]{\tiny 52 iMod, 17 cond.}}}
 & OperonGAT (64-mode) & $-0.394 \pm 0.014$ & $-0.338$ & $17.9\%$ & $9.6$ & $-0.467 \pm 0.019$ & $4.1$ \\
 & Op-JEPA (frozen, 64-mode) & $-0.579 \pm 0.039$ & $-0.729$ & $12.2\%$ & $5.0$ & $-0.493 \pm 0.067$ & $3.7$ \\
 & Op-JEPA (fine-tuned, 64-mode) & $-0.579 \pm 0.039$ & $-0.729$ & $12.2\%$ & $5.0$ & $-0.496 \pm 0.051$ & $3.8$ \\
 & Op-JEPA (frozen, 16-mode) & $-0.589 \pm 0.021$ & $-0.706$ & $5.8\%$ & $5.2$ & $-0.465 \pm 0.030$ & $4.0$ \\
\bottomrule
\end{tabular}
\end{table}

\end{document}